\PassOptionsToPackage{dvipsnames}{xcolor}
\documentclass[10pt]{article} %
\usepackage[preprint]{tmlr}

\usepackage[utf8]{inputenc} %
\usepackage[T1]{fontenc}    %
\usepackage{url}            %
\usepackage{xurl} 
\usepackage{tabularray}
\UseTblrLibrary{
  booktabs,
}
\usepackage{siunitx}
\usepackage{multirow}
\UseTblrLibrary{siunitx}
\usepackage{amsfonts}       %
\usepackage{nicefrac}       %
\usepackage{enumitem}
\newlength{\barwidth}
\usepackage{amsmath}
\usepackage[pagebackref,breaklinks,colorlinks]{hyperref}
\usepackage[capitalise,noabbrev]{cleveref}
\usepackage{tabularray}
\DeclareMathOperator{\similarity}{sim}
\usepackage{microtype}      %
\usepackage{xcolor}         %
\usepackage{tcolorbox}
\usepackage{xspace}
\usepackage{tikz}
\usepackage{pgfplots}
\usepackage{pgffor}
\usepackage{wrapfig}
\usepackage{fontawesome6}
\usepackage[T1]{fontenc}
\usetikzlibrary{
    arrows.meta,
    calc,
    fit,
    matrix,
    positioning,
    shadows,
    tikzmark,
    backgrounds
}
\usepgfplotslibrary{
    groupplots,
    colorbrewer,
}
\pgfplotsset{
  compat=1.18,
  cycle list/Dark2,%
}
\pgfdeclarelayer{background}
\pgfdeclarelayer{foreground}
\pgfsetlayers{background,main,foreground}   %

\colorlet{highlight}{BurntOrange!15}
\makeatletter
\DeclareRobustCommand{\METHODNAME}{%
  VD-CBM\@ifnextchar.{}{\xspace}%
}
\makeatother

\usepackage{caption}
\usepackage{floatrow}
\usepackage{subcaption}

\hypersetup{
  breaklinks,
  colorlinks,
  linkcolor = BrickRed,
  citecolor = RoyalBlue,%
  urlcolor  = WildStrawberry,
}

\title{Investigating the role of alignment in multimodal concept bottleneck models}

\title{\centering Investigating the role of alignment in multimodal concept bottleneck models\par}

\author{%
  \begin{minipage}{\textwidth}
    \centering
    \textbf{Martine Hjelkrem-Tan}$^{1,\dagger}$\qquad
    \textbf{Rwiddhi Chakraborty}$^{2,\dagger}$\qquad
    \textbf{Ad\'in Ram\'irez~Rivera}$^{1}$\\[6pt]
    \normalfont
    \begin{tabular}[t]{@{}c@{}}
      $^{1}$University of Oslo\\
      {\small Department of Informatics}
    \end{tabular}\qquad\qquad
    \begin{tabular}[t]{@{}c@{}}
      $^{2}$University of Copenhagen\\
      {\small Department of Computer Science}
    \end{tabular}\\[8pt]
    \texttt{\scriptsize matan@uio.no, rwiddhi.chakraborty@di.ku.dk, adinr@uio.no}
  \end{minipage}%
}

\def\month{MM}  %
\def\year{YYYY} %
\def\openreview{\url{https://openreview.net/forum?id=XXXX}} %

\begin{document}

\maketitle
\makeatletter\if@accepted\renewcommand{\thefootnote}{}\footnotetext{$^{\dagger}$Equal contribution.}\renewcommand{\thefootnote}{\arabic{footnote}}\fi\makeatother

\begin{abstract}
  Concept Bottleneck Models (CBMs) are architectures in explainable AI that provide a reasonable trade-off between accuracy and explainability in modern deep learning. While heavily used in interpretability research, they are susceptible to various issues, such as relying on irrelevant concepts for high predictive accuracy and having poor visual faithfulness. These issues extend to multimodal CBM architectures as well. In this paper, we explore the relatively underserved question of how multimodal alignment in CBMs affects predictive accuracy, visual faithfulness, and explainability. Our results shed light on the interplay among what representations to align, how to align them, and the impact of these choices on predictive performance and interpretability, providing insights for the future development of multimodal CBMs.  
\end{abstract}

\section{Introduction}\label{sec:intro}
Concept Bottleneck Models (CBMs) are models that seek to produce human-interpretable explanations of model decisions, towards explainable artificial intelligence (XAI). They have been widely adopted in a variety of domains due to the need to increase trust in black-box decision making that is a feature (or a bug?) of modern deep learning architectures~\citep{rudin2019stop, rudin2019we, rudin2022interpretable}. The key input involves a set of \textit{concepts} that are either annotated by humans (expensive), or generated by large language models (cheap, but may be unreliable) in the text modality, in addition to image data. While CBMs have proven to be a useful development towards XAI, they suffer from a variety of issues, as documented comprehensively in the literature~\citep{espinosa2022concept, selvaraj2024improving, srivastava2025vlgcbmtrainingconceptbottleneck, Tapli_2026_CVPR}. The most nefarious of these issues include: (i) \textit{information leakage}, where random or irrelevant concepts can be exploited for high predictive accuracy, (ii) \textit{linearity}, where the concept prediction space is assumed to be a linear subspace of the encoder, ignoring crucial non-linear interactions in the representations, and (iii) poor visual faithfulness in multimodal CBMs, which is the tendency of CBMs to ignore direct visual evidence in favour of more semantic representations that aid predictive accuracy. We position our work on the third issue. 

Among multimodal vision-language models (VLMs), architectures similar to CLIP~\citep{radford2021clip} have been widely used in the CBM architecture due to powerful representations in both vision and text modalities, owing to the large variety of available training data pairs \citep{oikarinen2023labelfreeconceptbottleneckmodels, yang2023languagebottlelanguagemodel, prasse2024dcbm, xie2025discoveringfinegrainedvisualconceptrelations}. The benefit of using CLIP is that representations, while expensive to train, are cheap to \textit{extract}, since both the vision and text encoders align in the same semantic space. As a result, CBMs could use both images and text concepts as inputs, and use CLIP to generate multimodal representations on the fly. While this approach has been useful, it also raises two key issues---those of visual faithfulness and visual discriminability. Since CLIP has been trained jointly on vision and text pairs, it has learned broad, semantic representations of images and text, and struggles with discrimination in the visual space exclusively~\citep{liu2025datalanguagesupervisionmakes}. This is in contrast to state-of-the-art vision models, e.g., the DINO family~\citep{oquab2024dinov2, simeoni2025dinov3}, where the visual feature space is richer. Figure~\ref{fig:teaser} illustrates this issue. On an example class in the CUB-200 birds dataset~\citep{cub200} called \textit{Laysan Albatross}, we illustrate example concepts extracted by a CLIP-based CBM, contrasted with those extracted by a CBM with a pure vision encoder (in this case, DINOv2~\citep{oquab2024dinov2}). We notice two issues with the CLIP-based model that stand out: first, that it encodes a semantic concept for the bird that is not visual (``a raucous call''), and second, that it mistakes the color of the head. The \textit{Laysan Albatross} does indeed have a raucous call, but this information is not conveyed by the \textit{image} specifically, and if we wish to design interpretable models, they must necessarily rely only on the information the query image contains, and represent it finely enough to distinguish a white head from a green one. 

\cite{Tapli_2026_CVPR} provide a recent analysis of multimodal CBMs on the connection between vision encoder backbones, concept relevance, predictive accuracy, and explainability abilities on different datasets. However, we believe that a key aspect of multimodality is lacking in the CBM literature---that of \textit{alignment}. Alignment is central to multimodal learning, as this is the computational mechanism behind the fusion of different modalities. Yet, to the best of our knowledge, no current work in multimodal CBMs puts the alignment process front and centre of the XAI discussion. This framing is important, as it affects what representations we align and where they come from, how we align them, and, most importantly, what effects they have on predictive performance and explainability. In our paper, we address this gap. We note that the challenge in adopting non-CLIP-based vision encoders (e.g., DINO) in CBMs is due to the fact that both the vision and text CLIP representations exist in the \textit{same representation space}. If we were to use a different vision encoder, we need to train an appropriate projection between these two spaces. In our work, we adopt a contrastive alignment strategy based on InfoNCE~\citep{oord2019representationlearningcontrastivepredictive}, that projects from CLIP's text encoder into DINO's vision space (over the class tokens), allowing CLIP-like comparison of images and text while preserving the richer DINO vision representations.
We then train a linear bottleneck layer on top of these learned representations, completing the construction of the CBM.

Our main demonstration is that this recipe can achieve significantly improved predictive performance and reasonable explainability capabilities, \textit{even though visual faithfulness was never part of the loss}.
Further, we find that predictive performance is largely insensitive to the amount of training data for the alignment layer.
To interpret these results, we distinguish between visual \textit{faithfulness}, which refers to the ability of models to assign high scores only to concepts that are actually visible in the image, and visual \textit{discriminability}, which refers to the ability of models to exploit visual features for the downstream task.
As our results will show, these two abilities are not necessarily related to each other.
Note that both are distinct from visual \textit{grounding}, i.e., the ability to spatially locate concepts in an image, which we do not evaluate.

Our paper does not present a new method, nor does it seek to propose one. Multimodal CBMs already exist in the literature. Our paper is a continuation of the tradition of a (growing) critique of CBMs, but with the multimodal alignment process itself as the core lens of analysis, with new results and insights on their pitfalls. 

\definecolor{DINOgreen}{RGB}{39, 139, 116}
\definecolor{DINOorange}{RGB}{230, 120, 60}
\definecolor{clipblue}{RGB}{80, 130, 190}

\begin{figure}[t]
    \centering
    \begin{minipage}[c]{0.58\textwidth}
        \begin{tcolorbox}[colframe=clipblue, colback=white, title=CLIP: contributing concepts, fonttitle=\footnotesize]\footnotesize
            ``a raucous call'' (non-visual), ``a large, green head'' (wrong color)
        \end{tcolorbox}
        \begin{tcolorbox}[colframe=DINOgreen, colback=white, title=DINO: contributing concepts, fonttitle=\footnotesize]\footnotesize
            ``a black and white head'', ``a white face and underparts'', ``white and black coloration''
        \end{tcolorbox}
    \end{minipage}
    \hfill
    \begin{minipage}[c]{0.38\textwidth}
        \centering
        \includegraphics[width=0.8\linewidth]{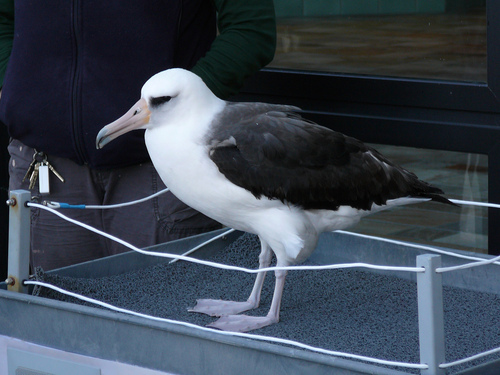} \\
        Class: \textit{Laysan Albatross}
    \end{minipage}
    \caption{CLIP-based concept bottleneck models often give high scores to non-visual and absent concepts. On an example class in the CUB dataset, CLIP encodes semantic concepts and misidentifies the color of the object, whereas the model that aligns text representations with DINO, which has stronger visual discriminability, attributes concepts that are more visually relevant and correct.}
    \label{fig:teaser}
\end{figure}

\section{Related Works}\label{sec:related-works}

\paragraph{Concept Bottleneck Models.}
Concept Bottleneck Models (CBMs) were introduced to include interpretability mapped to predefined human-understandable concepts as part of the model decision-making process~\citep{koh2020concept,kim2018interpretability}. By introducing an additional constrained layer before the prediction layer, the models were constrained parametrically to the predefined concepts, thus impacting accuracy but improving explainability~\citep{espinosa2022concept,galliamov2026concepts}. In addition, having an explicit mapping from the concepts to the class labels enabled test-time interventions and counterfactual analysis~\citep{abid2021meaningfully,bontempelli2023concept}. Modern methods adopt a different learning approach---for instance, DN-CBM~\citep{rao2024discoverthennametaskagnosticconceptbottlenecks} learns high-level features in an unsupervised fashion first through a sparse autoencoder, and then trains a bottleneck by aligning with the CLIP~\citep{radford2021clip} text features instead. 

\paragraph{CLIP-based CBMs.} The availability of CLIP as a zero-shot classifier that is aligned in both image and text space made it a natural candidate to be used in CBMs~\citep{yuksekgonul2023posthocconceptbottleneckmodels, panousis2024coarsetofineconceptbottleneckmodels}. The vision and text features could both be extracted in an aligned space, thus allowing for ready interpretation of text-based concepts with images. In addition, the reliance on human labels in the CBM pipeline was also circumvented by the usage of large language models (LLMs) as off-the-shelf concept generators~\citep{yang2023languagebottlelanguagemodel,oikarinen2023labelfreeconceptbottleneckmodels}. However, the CLIP-based approach has an important caveat---models are more semantically aligned than visually discriminative~\citep{esfandiarpoor2024if}, i.e., models frequently ignore the fine-grained visual information in the query image and prefer broader, semantic interpretations. \citet{selvaraj2024improving} mitigate this by re-introducing supervision.
A small set of human-labeled concepts is used to train an additional projection layer that aligns CLIP in a semi-supervised fashion.
However, this comes at the cost of the label-free pipeline that made CLIP-based CBMs attractive in the first place.  

\paragraph{Visual Grounding in CBMs.} 
There have been efforts to mitigate the visual grounding issue in CLIP-based models recently.
Some works use off-the-shelf foundation models to extract patches from images to better align with the CLIP embeddings~\citep{srivastava2025vlgcbmtrainingconceptbottleneck,prasse2024dcbm}, while \citet{panousis2024coarsetofineconceptbottleneckmodels} use the patch tokens in vision transformers to align to the CLIP embeddings in a hierarchical fashion. 
In all these works, CLIP is the major text and vision backbone. To consider pure vision backbones, such as DINO, DOT-CBM~\citep{xie2025discoveringfinegrainedvisualconceptrelations} frames concept and image patch alignment as an optimal transport problem. While their approach achieves improved visual grounding through concept heatmaps, the method sacrifices predictive performance by utilizing the patch tokens, which are less discriminative for fine-grained classification.
Our later comparison with DOT-CBM highlights this trade-off. Even though DOT-CBM has explicit grounding capabilities, as our results demonstrate, the class-token alignment approach outperforms DOT-CBM and CLIP-based CBMs in terms of predictive accuracy and visual discriminability.

\section{DINO and CLIP: A tale of two encoders}\label{sec:method}

CLIP is trained to align images and text in a shared embedding space using a contrastive objective. The architecture consists of an image encoder $f_I$ and a text encoder $f_T$, trained jointly over batches of image-text pairs $\{(x_i, t_i)\}_{i=1}^B$ with an InfoNCE-style contrastive loss~\citep{oord2019representationlearningcontrastivepredictive}:
\begin{align}\label{eq:clip-loss}
    \mathcal{L}_{\text{CLIP}}=
    &- \frac{1}{2B}\sum_{i=1}^B \log \frac{\exp (S_{ii}/\tau)}{\sum_{j=1}^B \exp (S_{ij}/\tau)}
    - \frac{1}{2B}\sum_{i=1}^B \log \frac{\exp (S_{ii}/\tau)}{\sum_{j=1}^B \exp(S_{ji}/\tau)}
\end{align}
where $S_{ij}=\similarity \left( f_I(x_i), f_T(t_j) \right)$, $\similarity(\cdot, \cdot)$ is the cosine similarity, and $\tau$ is a temperature parameter.
This maximizes the similarity for the true pair while minimizing it for disparate pairs in the batch.

The DINO family~\citep{caron2021emerging, oquab2024dinov2, simeoni2025dinov3} of self-supervised vision encoders is trained in a teacher-student distillation framework by matching the outputs of different augmented views.
DINOv2~\citep{oquab2024dinov2} and DINOv3~\citep{simeoni2025dinov3} further introduce a dense masked image modeling objective over the patch tokens.
These \textit{vision-only} self-supervised encoders learn to discriminate images based on \textit{visual appearance}, rather than semantic similarity through text alignment.

Concretely, given a sample image $x_i$, the vision transformer backbone produces a representation $f_\theta(x_i) \in \mathbb{R}^{(1+p)\times d}$, where $p$ represents the number of patches, and $d$ the feature dimensionality. 
The patch representations are useful for dense downstream tasks, but are less discriminative for classification (\cref{sec:cls-vs-patch}).
In our case, we use the $\texttt{CLS}$ token representation from the final hidden layer, as this represents the global image representation for vision transformers~\citep{dosovitskiy2020image}.

\begin{align}
    z_i = f_\theta(x_i)_{\texttt{CLS}} \in \mathbb{R}^d.
\end{align}

\paragraph{Why DINO.}
Both DINOv2 and DINOv3 are state-of-the-art vision encoders. They were also trained purely on vision data. This allows a clearer comparison between alignment mechanisms, and between semantic and fine-grained representations.

\paragraph{Fine-grained Image Classification.}
We perform a kNN evaluation on frozen representations for DINOv2 and CLIP on CUB-200, a canonical birds dataset for fine-grained classification. 
The results are presented in Table~\ref{tab:cub_knn_results}. We observe a clear difference immediately. The DINOv2 features are better suited for fine-grained evaluation, where we observe improvements of $\sim 14$ and $\sim 4$ percentage points in top-1 and top-5 accuracy.

\paragraph{DINO is simple to align with CLIP.}
\citep{huh2024platonic} show that vision and text encoders often align surprisingly well out of the box, despite differences in architectures, training frameworks, and even data modalities. This indicates that DINO could be simple to align with CLIP. 
To probe this, we measure the alignment score between the CLIP text encoder and the CLIP, DINOv2, and DINOv3 vision encoders, following the protocol of \citet{huh2024platonic}.
The alignment score is a mutual nearest-neighbor metric that measures the average overlap of the $k=10$ nearest-neighbor sets of two models. We compute this score over $1024$ image-text pairs from the Wikipedia captions dataset \citep{wit}.
Both DINOv2 and DINOv3 score $\sim 0.16$ on alignment with the CLIP text encoder, while the CLIP vision encoder scores $\sim0.21$ (ViT-B column of \cref{tab:alignment}).
These scores reflect that the DINO models have a neighbor overlap with CLIP that is much higher than chance\footnote{Chance would be $k/(N-1)=10/1023=0.0098$.}, although, unlike CLIP, they received no text-alignment training.
These results, together with the fine-grained classification results above, form the motivation for aligning the spaces.

\begin{table}[t]
\centering
\caption{kNN classification (top-1 and top-5 accuracy) on CUB-200 using frozen vision features ($k=20$). DINOv2 significantly outperforms CLIP due to its richer prior representations. }
\label{tab:cub_knn_results}
\small
\begin{tabular}{l l c c}
\hline
\text{Encoder} & \text{Feature} & \text{Top-1} & \text{Top-5} \\
\hline
DINOv2 ViT-B/14 & CLS token       & \textbf{86.71}\% & \textbf{98.21}\% \\
CLIP ViT-B/16       & Image embedding & 72.61\% & 94.13\% \\
\hline
\end{tabular}
\end{table}

\section{Aligning representation spaces}\label{sec:analysis}

In this section, we outline the details of a CBM with a simple alignment recipe. 
A large part of the popularity of CLIP-based representations is the fact that multimodal representations are ``free,'' i.e., since both the text and vision encoders were trained jointly, they exist in the same semantic space. As a result, no further alignment is necessary, and frozen representations can be used in downstream tasks. In our case, since DINO and CLIP were trained separately with separate objectives, we need to train a projection to align the representations. 

\subsection{Aligning CLIP text encoder to DINO vision encoder}
To leverage the discriminative abilities of vision models in CLIP-based CBMs, we learn a simple alignment bridge from the CLIP text embedding space $\mathcal{Z}_T$ to the DINO embedding space $\mathcal{Z}_I$. 
Let $f_D\colon\mathcal{I}\to\mathcal{Z}_I$ be the vision encoder and $f_T\colon\mathcal{T}\to\mathcal{Z}_T$ the CLIP text encoder.
We define a projection $g_\phi\colon\mathcal{Z}_T\to\mathcal{Z}_I$. Given the visual features $f_D(x_i)$ and the projected CLIP text features $g_\phi(f_T(t_j))$, we can define a similarity function:
\begin{align}\label{eq:concept-matrix}
    \tilde{S}_{ij} = \similarity( f_D(x_i), g_\phi(f_T(t_j))).
\end{align}

As a result, \cref{eq:concept-matrix} gives us access to the multimodal representation space that is now aligned between two disparate encoders.

In practice, the similarity function is the cosine similarity, and the projection $g_\phi\colon\mathcal{Z}_T\to\mathcal{Z}_I$  is a 3-layer MLP trained on image-text pairs following \cref{eq:clip-loss},
\begin{align}\label{eq:alignment-loss}
    \mathcal{L}_{\text{ALIGN}}=
    &- \frac{1}{2B}\sum_{i=1}^B \log \frac{\exp (\tilde S_{ii}/ \tau)}{\sum_{j=1}^B \exp (\tilde S_{ij}/\tau)}
    - \frac{1}{2B}\sum_{i=1}^B \log \frac{\exp (\tilde S_{ii}/\tau)}{\sum_{j=1}^B \exp(\tilde S_{ji}/\tau)},
\end{align}
where we follow \citet{radford2021clip} and use $\tau=0.07$. \Cref{sec:implementation} gives the architecture and training details.

The final issue is the dataset we choose for contrastive training. Any dataset with image-text pairs would work. In this paper, we experimented with both ImageNet-Captions~\citep{fang2022data} and Conceptual Captions (CC3M)~\citep{sharma2018conceptual}, and eventually chose CC3M due to its larger coverage and diversity. We present results for ImageNet-Captions in \cref{sec:ImageNet-captions}.

\begin{figure}
    \centering
    \resizebox{0.6\linewidth}{!}{%
    \input{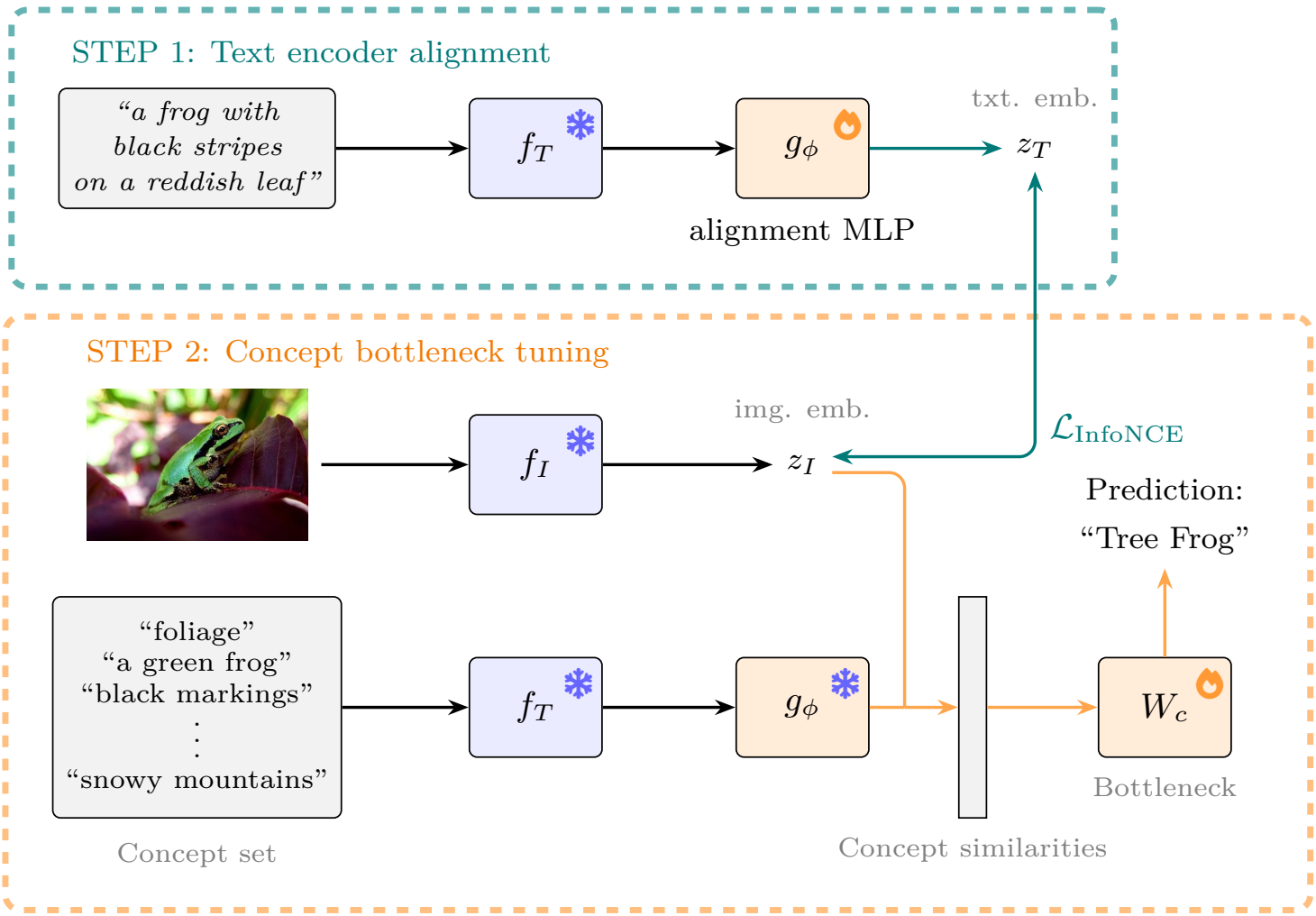}
    }
    \caption{A simple recipe that proceeds in two stages. First, we train a projection layer from the CLIP text space to the DINO vision space using a contrastive InfoNCE loss. In the second stage, given a new dataset and its corresponding concepts, we extract concept features through this pretrained model and train a concept bottleneck layer using a standard cross-entropy loss.}
    \label{fig:method}
\end{figure}

\subsection{The (Aligned) Concept Bottleneck Model}

Given the pretrained model, we now design the concept learner, illustrated in \cref{fig:method}. 
CBMs map learned representations to human-interpretable concepts before making predictions. 
Given a dataset $D = \{(x_i, y_i)\}_{i=1}^{N}$ (disjoint from the contrastive training data) and a set of concepts $C=\{c_1, \dots, c_K\}$, we extract the concept scores through \cref{eq:concept-matrix}, giving the concept matrix $M \in \mathbb{R}^{N \times K}$, where $N$ is the number of images and $K$ the number of concepts. 
This matrix is then used to train the bottleneck layer for the final predictions, in the following way.
We train a linear downstream predictor $W_c: C \to L$, where $L$ is the label space, with a standard cross-entropy (CE) loss
\begin{equation}\label{eq:cbm}
\mathcal{L}_{\text{CBM}} = \text{CE}\big(W_c(M)_i, y_i \big) + \lambda||w||_2^2,    
\end{equation}
where 
the predictor parameters $w$ are regularized with regularization strength $\lambda\geq0$, and
$y_i$ is the ground-truth label for sample $i$ in the dataset.

In the canonical CBM conception, \cref{eq:cbm} is instantiated as either a learnable linear layer or a generalized linear solver from any of the established machine learning libraries. In our paper, we train a linear layer in PyTorch~\citep{paszke2019pytorch} with the hyperparameters in \cref{sec:implementation}. For shorthand convenience, we call this model the Visually Discriminative Concept Bottleneck Model (\METHODNAME). We clarify again that this is not to be interpreted as a novel method, but rather as a category of CBM designed for analyzing the role of alignment.

\paragraph{Intuition.}
We furnish some intuition as to why this approach works. CLIP's joint contrastive training strategy encourages embeddings of visually different images to be close to each other if they have similar captions. This incentive causes the loss of the fine-grained visual detail that made these images different in the first place. By using a frozen vision encoder such as DINO and \textit{exclusively} training a mapping from CLIP text space to DINO's rich (and fixed) vision space, we ensure that this loss of visual detail does not take place. It is only the text embeddings that are adjusted by the loss to anchor themselves to the fixed image representations. This approach encourages strong visual discriminative ability in the representation learner.
\section{Experiments}\label{sec:results}
\paragraph{Models.}
We directly compare the CBM performance of CLIP~\citep{radford2021clip} with DINOv2~\citep{oquab2024dinov2} and DINOv3~\citep{simeoni2025dinov3} for the ViT-B and ViT-L architectures. For more modern alignment spaces, we consider SigLIP and BLIP-2~\citep{zhai2023siglip, li2023blip2}. We choose LF-CBM~\citep{oikarinen2023labelfreeconceptbottleneckmodels}, LaBo~\citep{yang2023languagebottlelanguagemodel}, CDM~\citep{panousis2024coarsetofineconceptbottleneckmodels}, DCBM~\citep{prasse2024dcbm}, DN-CBM~\citep{rao2024discoverthennametaskagnosticconceptbottlenecks}, DOT-CBM~\citep{xie2025discoveringfinegrainedvisualconceptrelations}, and DCLIP~\citep{menonvisual} as the multimodal CBM baselines. 

\paragraph{Benchmark datasets.}
We evaluate on six benchmark datasets commonly used in the CBM literature: ImageNet-1k~\citep{imagenet}, Places365~\citep{places365}, CUB~\citep{cub200}, Animals with Attributes 2 (AwA2)~\citep{awa2}, and CIFAR-100/10~\citep{cifar}.
In addition to class labels, CUB and AwA2 have attribute labels for 312 bird attributes (wing color, beak shape, belly pattern) and 85 animal attributes (stripes, fur, water), respectively. Excluding AwA2, whose attributes are provided, we use the concept annotations provided by \citet{oikarinen2023labelfreeconceptbottleneckmodels} for all our experiments.

\subsection{Main Results}

We evaluate the standard CLIP-based CBM baselines and the other baselines separately, to better illustrate the usefulness of a pure vision encoder against a multimodal aligned encoder, and to illustrate the usefulness of the simple alignment recipe (\cref{eq:alignment-loss,eq:cbm}) against other popular CBM approaches in the literature. 

In \cref{tab:cls-acc} we show the classification performance of \METHODNAME using DINOv2/DINOv3 compared to VLM baselines.
CLIP is the most relevant baseline, as the established CBM methods we compare to almost all use CLIP's encoders.
We include SigLIP~\citep{zhai2023siglip} and BLIP-2~\citep{li2023blip2} for comparison against more recent VLMs.
We observe a notable jump in performance using the DINO vision encoders, which we attribute to the DINO models' superior visual discriminability.
In particular, ImageNet-1k sees an improvement of approximately 5 percentage points, CUB 11.5, CIFAR-100 9, CIFAR-10 3, and AwA2 2.3 when comparing \METHODNAME/DINOv3 with CLIP for the ViT-B architecture.
The pattern holds against the more recent vision-language encoders SigLIP~\citep{zhai2023siglip} and BLIP-2~\citep{li2023blip2}.
Places365 is the exception: \METHODNAME/DINOv3 improves on CLIP, but SigLIP closely matches it at ViT-B and leads by 0.6 points at ViT-L.
In general, we observe that the performance gap is larger if the benchmark requires fine-grained visual discrimination as opposed to semantic context. 
CUB sees the largest improvement, as performance hinges on distinguishing visual details that separate similar-looking species.
Meanwhile, Places365 is a scene recognition benchmark, which depends on a general, semantic understanding of environment layouts.
For ViT-L we see a similar pattern across all benchmarks.

BLIP-2 uses the same frozen CLIP ViT-L/14 encoder as our CLIP baseline, but replaces CLIP's projection with a Q-Former, a transformer that compresses the image into 32 learned query tokens trained to retain the information most relevant to the paired caption.
With the vision encoder held fixed, CUB accuracy falls from 82.97 to 68.81 while the change in CIFAR-10 performance is minimal. This indicates that the compressed query representations discard the fine-grained visual detail that is important for CUB. 
The same effect appears in milder form within CLIP itself.
When we compare CLIP's features before and after its final projection layer, the pre-projection encoder features perform better in 11 of 12 dataset-architecture combinations, although the performance gap is small (see \cref{app:linear-probe}).
This suggests that aligning the vision features to the text space loses visual detail, and this loss only amplifies the more compressed the aligned representations are. 

To contextualize our results in the CBM literature, we compare with baselines in \cref{tab:cbm-comparison}. 
\METHODNAME increases performance over all baselines, across the two different vision transformer architectures. We point in particular to the improved performance on CUB, ImageNet-1k and Places365. We outperform DOT-CBM, which is the closest baseline in terms of choosing an exclusively image-trained encoder. 
Overall, the ViT-L backbone leads to the best results; however, we find the marginal gains on the ViT-B backbone over other CBMs also impressive. 

\begin{table}[tb]
    \centering
    \footnotesize
    \caption{CBM benchmark. Top-1 accuracy (\%) using vision encoders from different frameworks. We show results for both base and large ViT architectures. \METHODNAME leverages pure vision encoders for improved performance.
    BLIP-2~\citep{li2023blip2} uses the same frozen CLIP ViT-L/14 vision encoder as our CLIP baseline and differs only in the alignment mechanism; we report mean aggregation over its 32 query tokens as this outperformed the max aggregation BLIP-2 uses by default. No ViT-B Q-Former checkpoint exists.
    }
    \label{tab:cls-acc}
    \vspace*{-5pt}
    \resizebox{\linewidth}{!}{%
    \begin{tblr}{
      colspec={llcccccccccccc},
      colsep=2pt,
      stretch=0,
      column{2}={rightsep=10pt},
      column{9}={leftsep=5pt},
    }
    \toprule
    & & \SetCell[c=6]{c} ViT-B &&&&&& \SetCell[c=6]{c} ViT-L \\
    \cmidrule[r]{3-8}
    \cmidrule[l]{9-14}
    Method & Vis. Enc. & IN1k & CUB & Cif100 & Cif10 & Places & AwA2 & IN1k & CUB & Cif100 & Cif10 & Places & AwA2 \\
    \midrule
    Baseline & CLIP \citep{radford2021clip}
      & 79.09 & 76.91 & 81.59 & 95.37 & 55.08 & 95.34
      & 83.81 & 82.97 & 87.05 & 97.82 & 55.65 & 97.12 \\
    & SigLIP \citep{zhai2023siglip}
      & 83.01 & 79.06 & 82.94 & 95.38 &  \textbf{55.93} & 95.97
      & 85.80 & 83.66 & 88.68 & 97.89 &  \textbf{56.99} & 97.41 \\
    & BLIP-2 \citep{li2023blip2}
      & -- & -- & -- & -- & -- & --
      & 81.41 & 68.81 & 86.03 & 97.63 & 55.16 & 96.45 \\
    \METHODNAME & DINOv2 \citep{oquab2024dinov2}
      & 83.69 & 88.38 & \textbf{90.63} & \textbf{98.41} & 54.39 & 97.59
      & 85.32 & \textbf{88.45} & 93.42 & 99.23 & 54.66 & \textbf{97.81} \\
    & DINOv3 \citep{simeoni2025dinov3}
      & \textbf{84.05} & \textbf{88.47} & \textbf{90.63} & \text{98.40} & 55.90 & \textbf{97.62}
      & \textbf{86.52} & 88.42 & \textbf{93.43} & \textbf{99.24} & 56.37 & \textbf{97.81} \\
    \bottomrule
    \end{tblr}}%
\end{table}

\begin{table}[tb]
    \centering
    \footnotesize
    \caption{Performance of \METHODNAME in comparison to prior work. We report the Top-1 accuracy (\%) for both ViT-B and ViT-L architectures.
    `*' indicates results reported by the respective baseline; otherwise, baseline results are reported from \citet{prasse2024dcbm}.
    `-' indicates that the result was not reported.
    }
    \vspace*{-5pt}
    \label{tab:cbm-comparison}
    \resizebox{\linewidth}{!}{%
    \begin{tblr}{
      colspec={llcccccccccccc},
      colsep=2pt,
      stretch=0,
      column{2}={rightsep=10pt},
      column{9}={leftsep=5pt},
    }
    \toprule
    & & \SetCell[c=6]{c} ViT-B &&&&&& \SetCell[c=6]{c} ViT-L \\
    \cmidrule[r]{3-8}
    \cmidrule[l]{9-14}
    Method & Vis. Enc. & IN1k & CUB & Cif100 & Cif10 & Places & AwA2 & IN1k & CUB & Cif100 & Cif10 & Places & AwA2 \\
    \midrule
    LF-CBM~\citep{oikarinen2023labelfreeconceptbottleneckmodels} & CLIP
      & 75.4 & 74.0 & 77.4 & 94.7 & 48.2 & -
      & - & 80.1 & 83.9 & 97.2 & 49.4 & - \\
    LaBo~\citep{yang2023languagebottlelanguagemodel} & CLIP
      & 78.9 & - & 81.2 & 95.7 & - & -
      & 84.0 & - & 86.0 & 97.8 & - & - \\
    CDM~\citep{panousis2024coarsetofineconceptbottleneckmodels} & CLIP
      & 79.3 & 79.5 & 80.5 & 95.3 & 52.6 & -
      & 83.4 & - & 82.2 & 95.9 & 55.2 & - \\
    DN-CBM*~\citep{rao2024discoverthennametaskagnosticconceptbottlenecks} & CLIP
      & 79.5 & - & 82.1 & 96.0 & 55.1 & -
      & 83.6 & - & 86.0 & 98.1 & 55.6 & - \\
    DCLIP~\citep{menonvisual} & CLIP
      & 68.0 & 57.8 & - & - & 40.3 & -
      & 75.0 & 63.5 & - & - & 40.5 & - \\
    DCBM~\citep{prasse2024dcbm} & CLIP
      & 70.5 & 76.7 & 79.6 & 95.2 & 50.9 & 96.43
      & 77.8 & 82.4 & 85.6 & 97.7 & 52.1 & 97.71 \\
    DOT-CBM*~\citep{xie2025discoveringfinegrainedvisualconceptrelations} & DINOv2
      & - & - & - & - & - & -
      & 83.84 & 85.39 & 85.83 & - & 44.07 & 96.83 \\
    \midrule
    \METHODNAME & DINOv2
      & 83.69 & 88.38 & \textbf{90.63} & \textbf{98.41} & 54.39 & 97.59
      & 85.32 & \textbf{88.45} & 93.42 & 99.23 & 54.66 & \textbf{97.81} \\
    & DINOv3
      & \textbf{84.05} & \textbf{88.47} & \textbf{90.63} & 98.40 & \textbf{55.90} & \textbf{97.62}
      & \textbf{86.52} & 88.42 & \textbf{93.43} & \textbf{99.24} & \textbf{56.37} & \textbf{97.81} \\
    \bottomrule
    \end{tblr}}%
\end{table}

\begin{table}[t]
\centering
\vspace{-3pt}
\caption{Top concepts for Places365 when the projection is trained on CC3M vs.\ when the projection is trained on ImageNet-Captions (Non-CC3M). Due to CC3M's larger diversity and coverage, the concepts extracted are far more appropriate for some of the example classes shown.}
\label{tab:dataset-ablation}
\scriptsize
\setlength{\tabcolsep}{4pt}
\begin{tabular}{p{1.8cm} p{4.8cm} p{4.8cm}}
\toprule
\textbf{Class} & \textbf{CC3M top concepts} & \textbf{Non-CC3M top concepts} \\
\midrule

\texttt{airplane cabin} &
``a flight attendant'', ``controls for the airplane'', ``a tray table'' &
``a guinea pig'', ``a Buddhists'', ``a large, white mass'' \\

\texttt{bathroom} &
``a toilet'', ``a shower area'', ``a room with a sink'', ``a toilet brush'' &
``a family of penguins'', ``a anchor'', ``unemployment'', ``a bathtub'' \\

\texttt{bowling alley} &
``a bowling ball'', ``bowling pins'', ``bowling balls'', ``a high score'', ``a bowling shoe'' &
``court'', ``a key'', ``usually found in cities'', ``a scorpion'' \\

\texttt{bookstore} &
``aisles of books'', ``lots of shelves holding books'', ``a table of featured books'' &
``a keep'', ``a sign that says bookstore'', ``pebbles'' \\

\bottomrule
\end{tabular}
\vspace{-5pt}
\end{table}

\subsection{Dataset Ablation}
We recognize that the choice of dataset for contrastive training has an impact on the quality of concepts that the projector can learn. Thus, to probe the effect of the choice of image-caption dataset in training the alignment bridge in \cref{eq:alignment-loss}, we compare some class-wise concepts for Places365 extracted after training with ImageNet-Captions and CC3M in \cref{tab:dataset-ablation}. Due to CC3M's larger coverage and diversity, each class retains concepts that are quite appropriate to its context, as opposed to training with ImageNet-Captions, which holds some semantic relationships but also admits rather distant concepts (e.g., ``a family of penguins'' for the class ``bathroom'').

\section{Explanations and alignment}
While the test accuracies of \METHODNAME are significant improvements, the key point with CBMs is not just predictive performance, but also interpretability. In this section, we shed light on various aspects of interpretability. In particular, we look at sample explanations as compared to the CLIP-based CBM baseline, and we examine why a simple bridge works in terms of predictive accuracy in the first place. 
Additional examples (\cref{sec:sankey}) as well as results on the notion of \textit{label ambiguity} in ImageNet-1k (\cref{sec:label-abiguity}), the impact of vocabulary (\cref{app:vocabulary}), and retrieval (cross-modal and intra-modal; \cref{app:retrieval,sec:intra-modal}) are provided in the Appendix.

\newcommand{\cbmplot}[3]{%
  \begin{tikzpicture}
    \begin{axis}[
      xbar,
      xmin=0, xmax=#2,
      width=3.8cm, height=3.2cm,
      bar width=5pt,
      enlarge y limits=0.15,
      symbolic y coords={#3},
      ytick=data,
      yticklabel style={font=\tiny, text width=2.2cm, align=right},
      xticklabel style={font=\tiny},
      xtick=\empty,
      axis x line=none,
      axis y line=none,
      nodes near coords,
      nodes near coords style={font=\tiny, /pgf/number format/fixed, /pgf/number format/precision=2},
      point meta=explicit,
      clip=false,
    ]
      \addplot[fill=#1, draw=none] coordinates {#3};
    \end{axis}
  \end{tikzpicture}%
}

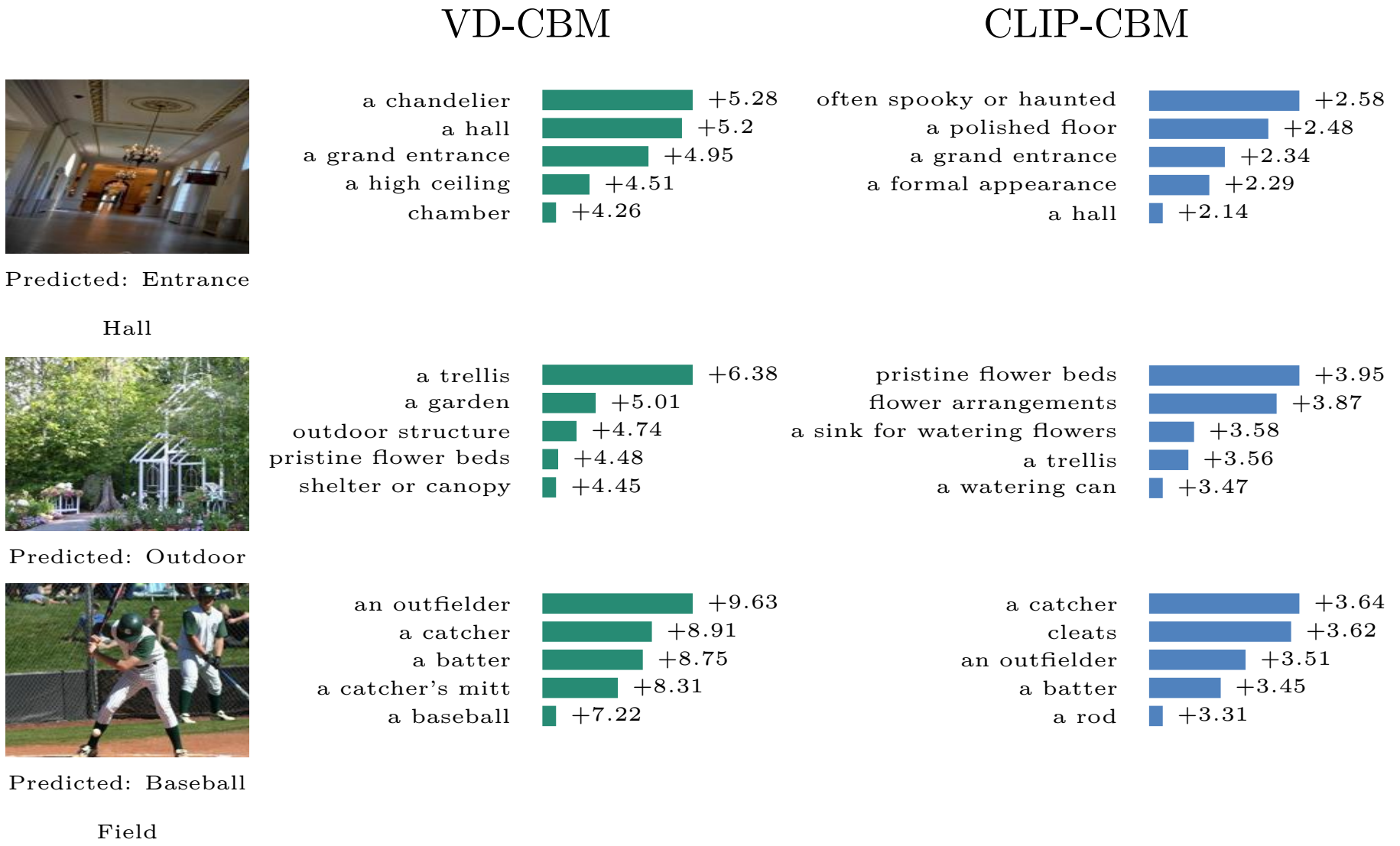
\begin{figure*}[t]
  \centering

    \begin{tabular}{@{}p{2.2cm}@{}@{}p{4.7cm}@{\hspace{-10pt}}@{}p{5.7cm}@{}}
    & \centering\text{\METHODNAME}
    & \centering\text{CLIP-CBM} \tabularnewline[2pt]

    \raisebox{-0.9\height}{%
      \begin{minipage}{2.2cm}
        \centering
        \includegraphics[width=2.1cm,height=1.5cm,viewport=30 30 200 200,clip]{figures/explanations/places365/dinov3/74.jpg}\\[-4pt]
        {\tiny Predicted: Entrance Hall} %
      \end{minipage}%
    }
    &
    \raisebox{-0.9\height}{%
      \begin{tikzpicture}
        \begin{axis}[
          xbar,
          width=3.0cm, 
          height=2.75cm,%
          bar width=5pt,
          symbolic y coords={chamber, a high ceiling, a grand entrance, a hall, a chandelier},
          ytick=data,
          yticklabel style={font=\tiny, 
            text width=2.1cm,%
            align=right},
          axis x line=none, 
          y axis line style = {draw=none},
          tick style={draw=none},%
          nodes near coords,
          nodes near coords style={font=\tiny},
          nodes near coords={+\pgfmathprintnumber{\pgfplotspointmeta}},%
        ]
          \addplot[fill=DINOgreen, draw=none] coordinates {
            (5.28,{a chandelier})%
            (5.20,{a hall})      %
            (4.95,{a grand entrance})%
            (4.51,{a high ceiling})  %
            (4.26,{chamber})    %
          };
        \end{axis}
      \end{tikzpicture}%
    }
    &
    \raisebox{-0.9\height}{%
      \begin{tikzpicture}
        \begin{axis}[
          xbar,
          width=3.0cm, 
          height=2.75cm,%
          bar width=5pt,
          symbolic y coords={a hall, a formal appearance, a grand entrance, a polished floor, often spooky or haunted},
          ytick=data,
          yticklabel style={font=\tiny, 
            text width=3.0cm,%
            align=right},
          axis x line=none, 
          y axis line style = {draw=none},
           tick style={draw=none},%
          nodes near coords,
          nodes near coords style={font=\tiny},
          nodes near coords={+\pgfmathprintnumber{\pgfplotspointmeta}},%
        ]
          \addplot[fill=clipblue, draw=none] coordinates {
            (2.58,{often spooky or haunted})  %
            (2.14,{a hall})   %
            (2.34,{a grand entrance})   %
            (2.48,{a polished floor})  %
            (2.29,{a formal appearance}) %
          };
        \end{axis}
      \end{tikzpicture}%
    }
    \tabularnewline[4pt]

    \raisebox{-0.9\height}{%
      \begin{minipage}{2.2cm}
        \centering
        \includegraphics[width=2.1cm,height=1.5cm,viewport=30 30 200 200,clip]{figures/explanations/places365/dinov3/130.jpg}\\[-4pt]
        {\tiny Predicted: Outdoor} %
      \end{minipage}%
    }
    &
    \raisebox{-0.9\height}{%
      \begin{tikzpicture}
        \begin{axis}[
          xbar,
          width=3.0cm, 
          height=2.75cm,%
          bar width=5pt,
          symbolic y coords={shelter or canopy, pristine flower beds, outdoor structure, a garden, a trellis},
          ytick=data,
          yticklabel style={font=\tiny, 
            text width=2.1cm,%
            align=right},
          axis x line=none, 
          y axis line style = {draw=none},
           tick style={draw=none},%
          nodes near coords,
          nodes near coords style={font=\tiny},
          nodes near coords={+\pgfmathprintnumber{\pgfplotspointmeta}},%
        ]
          \addplot[fill=DINOgreen, draw=none] coordinates {
            (6.38,{a trellis})   [+6.38]
            (5.01,{a garden})      [+5.01]
            (4.74,{outdoor structure})     [+4.74]
            (4.48,{pristine flower beds})  [+4.48]
            (4.45,{shelter or canopy})    [+4.45]
          };
        \end{axis}
      \end{tikzpicture}%
    }
    &
    \raisebox{-0.9\height}{%
      \begin{tikzpicture}
        \begin{axis}[
          xbar,
          width=3.0cm, 
          height=2.75cm,%
          bar width=5pt,
          symbolic y coords={a watering can, a trellis, a sink for watering flowers, flower arrangements, pristine flower beds},
          ytick=data,
          yticklabel style={font=\tiny, 
            text width=3.0cm,%
            align=right},
          axis x line=none, 
          y axis line style = {draw=none},
           tick style={draw=none},%
          nodes near coords,
          nodes near coords style={font=\tiny},
          nodes near coords={+\pgfmathprintnumber{\pgfplotspointmeta}},%
        ]
          \addplot[fill=clipblue, draw=none] coordinates {
            (3.95,{pristine flower beds})   [+3.95]
            (3.87,{flower arrangements})      [+3.87]
            (3.58,{a sink for watering flowers})     [+3.58]
            (3.56,{a trellis})  [+3.65]
            (3.47,{a watering can})    [+3.47]
          };
        \end{axis}
      \end{tikzpicture}%
    }
    \tabularnewline[4pt]

    \raisebox{-0.9\height}{%
      \begin{minipage}{2.2cm}
        \centering
        \includegraphics[width=2.1cm,height=1.5cm, viewport=50 40 230 230,clip]{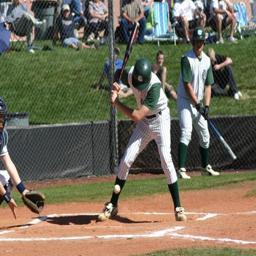}\\[-4pt]
        {\tiny Predicted: Baseball Field} %
      \end{minipage}%
    }
    &
        \raisebox{-0.9\height}{%
      \begin{tikzpicture}
        \begin{axis}[
          xbar,
          width=3.0cm, 
          height=2.75cm,%
          bar width=5pt,
          symbolic y coords={a baseball, {a catcher's mitt}, a batter, a catcher, an outfielder},
          ytick=data,
          yticklabel style={font=\tiny, 
            text width=2.1cm,%
            align=right},
          axis x line=none, 
          y axis line style = {draw=none},
           tick style={draw=none},%
          nodes near coords,
          nodes near coords style={font=\tiny},
          nodes near coords={+\pgfmathprintnumber{\pgfplotspointmeta}},%
        ]
          \addplot[fill=DINOgreen, draw=none] coordinates {
            (9.63,{an outfielder})   [+9.63]
            (8.91,{a catcher})      [+8.91]
            (8.75,{a batter})     [+8.75]
            (8.31,{a catcher's mitt})  [+8.31]
            (7.22,{a baseball})    [+7.22]
          };
        \end{axis}
      \end{tikzpicture}%
    }
    &
        \raisebox{-0.9\height}{%
      \begin{tikzpicture}
        \begin{axis}[
          xbar,
          width=3.0cm, 
          height=2.75cm,%
          bar width=5pt,
          symbolic y coords={a rod, a batter, an outfielder, cleats, a catcher},
          ytick=data,
          yticklabel style={font=\tiny, 
            text width=3.0cm,%
            align=right},
          axis x line=none, 
          y axis line style = {draw=none},
           tick style={draw=none},%
          nodes near coords,
          nodes near coords style={font=\tiny},
          nodes near coords={+\pgfmathprintnumber{\pgfplotspointmeta}},%
        ]
          \addplot[fill=clipblue, draw=none] coordinates {
            (3.64,{a catcher})   [+3.64]
            (3.62,{cleats})      [+3.62]
            (3.51,{an outfielder})     [+3.51]
            (3.45,{a batter})  [+ 3.45]
            (3.31,{a rod})    [+3.31]
          };
        \end{axis}
      \end{tikzpicture}%
    }
    \tabularnewline

  \end{tabular}

  \caption{\textbf{Comparing interpretability across vision encoders.} We show examples from the Places365 dataset with explanations consisting of top contributing concepts for \METHODNAME using DINOv3 and for the CLIP baseline. Our qualitative observations indicate that \METHODNAME finds more visually precise explanations for its predictions than the CLIP baseline.
  }
  \label{fig:concept-explanations}
  \vspace{-2pt}
\end{figure*}

\paragraph{Interpretability.}
In \cref{fig:concept-explanations} we show explanations for example images based on the top contributing concepts.
In general, we observe that while \METHODNAME tends to give similar concept explanations to the CLIP baseline, its explanations are more vision-specific, whereas CLIP more often scores semantically relevant concepts higher, e.g., ``often spooky or haunted'' vs.\ ``a chandelier'' in \cref{fig:concept-explanations}.

\begin{table}[t]
\centering
\footnotesize
\caption{Alignment score on $1024$ samples from the Wikipedia captions dataset \citep{wit}, following the protocol of \citet{huh2024platonic}. Training the bridge closes most of the alignment gap with CLIP, while retaining richer visual representations from the DINO models.}
\label{tab:alignment}
\begin{tblr}{
  colspec={llcc},
  colsep=2pt,
  stretch=0,
}
\toprule
Vision encoder & Text encoder & ViT-B & ViT-L \\
\midrule
CLIP & CLIP & 0.2068 & 0.2230 \\
DINOv2 & CLIP & 0.1593 & 0.1511 \\
DINOv3 & CLIP & 0.1560 & 0.1681 \\
\midrule
DINOv2 & CLIP + bridge & 0.1993 & 0.1908 \\
DINOv3 & CLIP + bridge & 0.1917 & 0.2062 \\
\bottomrule
\end{tblr}
\end{table}

\paragraph{Why a simple bridge works.}
In \cref{sec:method}, we noted the high alignment scores of the DINO models with the CLIP text encoder \textit{a priori}, an interesting phenomenon that has been pointed out in prior work~\citep{huh2024platonic}. The fact that these representations are already similar thus motivates a learnable mapping that transforms them appropriately. 
\Cref{tab:alignment} extends these results and shows the alignment score after training the bridge for each model.
The bridge aligns the DINO models with the CLIP text encoder almost as well as the CLIP vision encoder, even though it has been trained on far fewer image-text samples than CLIP.
This shows that a lightweight 3-layer MLP is sufficient, as this ``bridge'' closes much of the gap with CLIP.

\section{Effect of bridge training data size}\label{sec:scaling}

We present results using the bridge training data at different scales (\cref{tab:bridge-scaling}). We train the bridge on nested, seeded subsets of CC3M, and keep everything else fixed. We report the mean $\pm$ standard deviation over three independent subset draws. 
The accuracy numbers do not meaningfully change, suggesting robustness to the size of the training data used for the bridge. 
In contrast, the bridge validation loss decreases steadily with more data. Accuracy alone therefore does not tell us how well the text and image representations are aligned, which motivates evaluating concept alignment separately (\cref{sec:concept-alignment}).
We also verified that additional aligned pairs do not account for the improvement, by repeating the entire procedure with CLIP-L's own image encoder in place of DINOv3-L, keeping the setup unchanged. 

\begin{table}[tb]
    \centering
    \footnotesize
    \caption{Bridge-data scaling. DINOv3-L CBM top-1 accuracy (\%) as a function of the number of bridge training pairs, with everything else fixed. Rows at 100K and below report mean $\pm$ standard deviation over three subset draws. Bridge validation loss is the InfoNCE validation loss of the bridge.}
    \label{tab:bridge-scaling}
    \resizebox{\linewidth}{!}{%
    \begin{tblr}{
      colspec={lccccccc},
      colsep=4pt,
      stretch=0,
      column{2}={rightsep=10pt},
    }
    \toprule
    Bridge pairs & Bridge val.\ loss & IN1k & CUB & Cif100 & Cif10 & Places & AwA2 \\
    \midrule
    10K  & 5.36 & 86.14\,$\pm$\,0.04 & 89.26\,$\pm$\,0.05 & 93.17\,$\pm$\,0.20 & 98.97\,$\pm$\,0.06 & 56.19\,$\pm$\,0.02 & 97.47\,$\pm$\,0.09 \\
    50K  & 4.57 & 86.16\,$\pm$\,0.03 & 89.42\,$\pm$\,0.12 & 93.28\,$\pm$\,0.04 & 99.08\,$\pm$\,0.03 & 56.24\,$\pm$\,0.09 & 97.55\,$\pm$\,0.02 \\
    100K & 4.27 & 86.23\,$\pm$\,0.05 & 89.50\,$\pm$\,0.12 & 93.26\,$\pm$\,0.17 & 99.02\,$\pm$\,0.06 & 56.20\,$\pm$\,0.08 & 97.57\,$\pm$\,0.05 \\
    500K & 3.66 & 86.14 & 89.51 & 93.26 & 99.12 & 56.20 & 97.59 \\
    1M   & 3.49 & 86.21 & 89.20 & 93.16 & 99.17 & 56.32 & 97.65 \\
    2.9M (full) & 3.40 & 86.24 & 89.07 & 93.18 & 99.17 & 56.23 & 97.62 \\
    \midrule
    $\Delta$ (10K to full) & -1.96 & +0.10 & -0.19 & +0.01 & +0.20 & +0.04 & +0.15 \\
    \bottomrule
    \end{tblr}}%
\end{table}

\section{The role of alignment in visual discriminability and faithfulness}

A core tension in our paper is the difference between visual faithfulness and visual discriminability. The former refers to a model assigning high scores only to concepts that are visible in the image, while the latter refers to how well a model's visual features separate the classes of the downstream task. To better understand the role alignment plays here, we conduct two experiments: (i) we run linear probes on the frozen CLS and patch token representations, which are the alignment targets of \METHODNAME and DOT-CBM, respectively, and (ii) as a proxy for visual faithfulness, we compare how well the concept scores of CLIP and \METHODNAME align with the ground-truth concepts in the data. The first experiment shows how discriminative the two alignment targets are, with the encoder kept fixed. The second experiment compares concept alignment under two different alignment mechanisms: CLIP trains its vision and text encoders jointly, which favors a more semantic vision space, whereas \METHODNAME trains a separate bridge to a frozen, pure vision encoder, which preserves a more visually fine-grained space.

\subsection{CLS versus patch tokens}\label{sec:cls-vs-patch}

\METHODNAME aligns to the global \texttt{CLS} token rather than to the patch tokens used by DOT-CBM~\citep{xie2025discoveringfinegrainedvisualconceptrelations}.
To investigate the effect of the pooling strategy, we probe the same frozen encoders under three different strategies: the \texttt{CLS} token, the mean over the patch tokens, and an attention-pooled aggregation of the patch tokens.
The results are reported in \cref{tab:cls-vs-patch}.

For the DINO models, the \texttt{CLS} token is the more discriminative representation on five of the six benchmarks, and the performance gap is the largest where the label depends on fine visual detail.
On CUB, mean pooling over the patch tokens degrades performance by $27.19$ and $18.68$ points for DINOv2 and DINOv3, respectively.
Attention pooling also degrades performance by $4.98$ and $3.75$ points.
This is consistent with how the encoders are trained. DINOv2 and DINOv3 optimize the patch tokens with a dense masked image modeling objective~\citep{oquab2024dinov2, zhou2021ibot,simeoni2025dinov3} intended for dense prediction, so pooling them into a single vector for classification uses them against their purpose. This illustrates a nuanced point---the encoders we pick should be appropriate for the task we wish to solve. Since the CBM construction inherently trades off two tasks (predictive performance and explainability), we feel this analysis is even more relevant for the literature.  
The margins on CIFAR-10/100 and AwA2 are small, as these benchmarks sit close to saturation for the DINO backbones and depend less on fine visual detail.

Places365 is the only benchmark where using aggregated patch tokens sometimes resulted in increased performance for the DINO models.
We attribute this to the nature of the task, as scene recognition depends on evidence distributed across the image.
These results also corroborate the smaller margins observed for Places365 in \cref{tab:cls-acc}.
Overall, these observations support the claim that \texttt{CLS} tokens are more discriminative for fine-grained classification, which is a typical setting for CBMs.

\begin{table}[tb]
    \centering
    \footnotesize
    \caption{Linear probe on frozen features comparing \texttt{CLS} versus patch tokens for the ViT-L architecture. 
    \texttt{CLS} rows report absolute top-1 accuracy (\%); the pooling rows report the change from the \texttt{CLS} token in percentage points.
    Negative values indicate that the \texttt{CLS} token is the more discriminative representation. CLIP is probed on its pre-projection \texttt{CLS} token.}
    \label{tab:cls-vs-patch}
    \begin{tblr}{
      colspec={llcccccc},
      colsep=4pt,
      stretch=0,
      column{1}={rightsep=10pt},
    }
    \toprule
    Backbone & Feature & IN1k & CUB & Cif100 & Cif10 & Places & AwA2 \\
    \midrule
    DINOv2 \citep{oquab2024dinov2} & \texttt{CLS} & 86.24 & 91.20 & 93.98 & 99.32 & 55.51 & 98.30 \\
    & patch mean & -2.06 & -27.19 & -0.40 & -0.02 & +1.44 & -0.68 \\
    & attn pool  & -0.68 & -4.98 & -0.25 & -0.06 & +0.10 & -0.13 \\
    \midrule
    DINOv3 \citep{simeoni2025dinov3} & \texttt{CLS} & 87.00 & 91.68 & 93.96 & 99.30 & 57.36 & 98.37 \\
    & patch mean & -1.31 & -18.68 & -0.29 & -0.06 & +0.22 & -0.74 \\
    & attn pool  & -0.32 & -3.75 & -0.39 & -0.02 & -0.20 & -0.12 \\
    \midrule
    CLIP \citep{radford2021clip} & \texttt{CLS} & 84.46 & 85.92 & 87.46 & 98.18 & 56.44 & 98.05 \\
    & patch mean & -2.37 & -10.29 & +0.04 & -0.03 & -0.21 & -0.92 \\
    \bottomrule
    \end{tblr}%
\end{table}

\subsection{Concept alignment in CLIP and \METHODNAME}\label{sec:concept-alignment}

Next, we investigate how well ground-truth concepts are recovered using two different mechanisms of alignment, i.e., training vision and text encoders jointly as in CLIP, as opposed to learning a projection from text to vision. We run \METHODNAME (DINOv3, bridge trained on CC3M) on AwA2. We measure per-concept AUROC to rank classes or images for one concept. We also measure the top-$k$ overlap for concepts within a class or image. All models score higher than chance on AwA2. %
Although VD-CBM trails CLIP on all four measures, it recovers a substantial share of CLIP's concept alignment. This is notable given that CLIP trains the full encoders on $\sim$400M image-text pairs, while our bridge is trained on only 3M pairs with the encoders kept frozen. The remaining gap, despite VD-CBM's higher accuracy on AwA2, supports that stronger visual discrimination does not by itself yield better concept alignment. 

Note that concept alignment is an imperfect proxy for visual faithfulness since AwA2 attributes are annotated per class, not per image, and some are not visual (e.g., ``smelly''). This may favor models with a more semantic representation space, such as CLIP.
While CUB does provide image-level attributes, they are so fine-grained that they are unlikely to be covered by the general-purpose captions used for alignment. %

Our scaling experiment (\cref{sec:scaling}) shows that accuracy is largely insensitive to the amount of bridge training data, from 10K to 2.9M pairs. Whether the concept-alignment gap with CLIP closes at a larger scale remains open. We identify this as a concrete direction for future work.

Taken together, \Cref{sec:cls-vs-patch,sec:concept-alignment} demonstrate not only that alignment plays a key role in multimodal CBM construction, but also that what we align representations to (CLS or patch tokens) and \textit{how} we align them (joint contrastive training or projection training on frozen representations) matter for predictive performance and concept alignment. These aspects must all be considered to build multimodal CBMs for the future. 

\begin{table}[tb]
\centering
\footnotesize
\caption{Concept alignment on AwA2. Per-concept AUROC and per-row top-$k$ overlap, at the class and image level.}
\label{tab:awa2-grounding}
\begin{tblr}{
  colspec={lcccc},
  colsep=4pt,
  stretch=0,
}
\toprule
Model & Class AUROC & Class top-$k$ & Image AUROC & Image top-$k$ \\
\midrule
\METHODNAME/DINOv3-B & .716 & .513 & .666 & .467 \\
\METHODNAME/DINOv3-L & .693 & .476 & .652 & .449 \\
CLIP-L               & .763 & .545 & .697 & .498 \\
\midrule
chance               & .500 & .368 & .500 & .365 \\
\bottomrule
\end{tblr}
\end{table}

\section{Discussion and Future Work}\label{sec:conclusion}

In this work, we investigated the role alignment plays in multimodal CBMs. By training a simple projection layer from scratch between two representation spaces, we construct a CBM that allows us to investigate various aspects of explainability and predictive performance in multimodal CBMs. We showed that such a simple recipe can achieve significant predictive performance using powerful pretrained vision encoders. Through multiple experiments, we shed light on the effect of this recipe on explainability, the nuanced difference between visual discriminability and faithfulness, how different alignment approaches lead to different considerations, and the impact of the amount of training data for the projection layer. 
Our results extend the critique of CBMs through a new lens of multimodal alignment. In the future, we would like to extend our analysis to visual grounding, which we did not evaluate here.
In particular, while analyzing the class and patch token representations separately was a deliberate choice in this paper, we believe a more interesting dimension arises when they are studied in combination. We are also interested in adopting other, non-contrastive approaches to alignment in our analysis, and in studying the effect of scaling up training data on ground-truth concept alignment. 

\bibliographystyle{tmlr}
\bibliography{abrv,main}

\newpage
\clearpage
\appendix

\clearpage
\section*{Appendix}
The supplementary material is organized in the following way. In \cref{sec:implementation}, we discuss more details on the implementation. In \cref{sec:ImageNet-captions}, we perform an ablation using a different dataset to train the projector network. In \cref{app:linear-probe}, we report linear probe results on the frozen features of every encoder we evaluate, separating the contribution of the vision encoder from that of the concept bottleneck. In \cref{sec:label-abiguity}, we analyze label ambiguity in ImageNet-1k. In \cref{app:vocabulary}, we report the impact of concept vocabulary. In \cref{app:retrieval}, we report cross-modal and intra-modal retrieval results. In \cref{sec:intra-modal}, we present qualitative results on the intra-modal capabilities of a pure vision-trained encoder such as DINO. These illustrations complement the quantitative results presented in \cref{app:retrieval}. In \cref{sec:sankey}, we present additional qualitative results on the interpretability capabilities of \METHODNAME in contrast to the CLIP-based CBM. We conclude with \cref{sec:impact}, where we present the impact statement.

\begin{table}[!b]
\centering
\footnotesize
\caption{Overview of all assets used in this work.}
\label{tab:assets}
\begin{tblr}{
  colspec={lllX},
  colsep=2pt,
  stretch=1.0,
  rowsep=1.0pt,
}
\toprule
\textbf{Asset} & \textbf{Version} & \textbf{License} & \textbf{URL} \\
\midrule
\textit{Datasets} &&& \\
CUB-200-2011 \citep{cub200} & 1.0 & Non-commercial research use & \url{http://www.vision.caltech.edu/datasets/cub_200_2011/} \\
ImageNet-1k \citep{imagenet} & ILSVRC 2012 & Custom non-commercial & \url{https://image-net.org} \\
ImageNet-Captions \citep{imagenet-captions} & 1.0 & MIT & \url{https://github.com/mlfoundations/imagenet-captions} \\
Places365 \citep{places365} & Standard & CC BY 4.0 & \url{http://places2.csail.mit.edu} \\
Animals with Attributes 2 \citep{awa2} & 2.0 & Non-commercial research use & \url{https://cvml.ista.ac.at/AwA2/} \\
CIFAR-10 / CIFAR-100 \citep{cifar} & 1.0 & Non-commercial research use & \url{https://www.cs.toronto.edu/~kriz/cifar.html} \\
Conceptual Captions 3M \citep{sharma2018conceptual} & 3.3M pairs & Custom (free to use) & \url{https://github.com/google-research-datasets/conceptual-captions} \\
Wikipedia Captions \citep{wit} & 1.0 & CC BY-SA 3.0 & \url{https://github.com/google-research-datasets/wit} \\
\midrule
\textit{Models} &&& \\
CLIP \citep{radford2021clip} & ViT-B/16, ViT-L/14 & MIT & \url{https://github.com/openai/CLIP} \\ 
DINOv2 \citep{oquab2024dinov2} & ViT-B/14, ViT-L/14 & Apache 2.0 & \url{https://github.com/facebookresearch/dinov2} \\
DINOv3 \citep{simeoni2025dinov3} & ViT-B/16, ViT-L/16 & Apache 2.0 & \url{https://github.com/facebookresearch/dinov3} \\
\midrule
\textit{Code} &&& \\
\texttt{PyTorch} \citep{paszke2019pytorch} & 2.7.1 & BSD 3-Clause & \url{https://pytorch.org} \\
\texttt{platonic-rep} \citep{huh2024platonic} & 0.0.1 & MIT & \url{https://github.com/minyoungg/platonic-rep} \\
\bottomrule
\end{tblr}
\end{table}

\section{Implementation details}\label{sec:implementation}
\Cref{tab:assets} lists all assets used in this work.

The architecture details for training the alignment bridge $g_\phi$ are presented in \cref{tab:supp-architecture} for the DINOv2, DINOv3, and CLIP encoders.
The alignment projection $g_\phi\colon\mathbb{R}^{d_T}\to\mathbb{R}^{d}$ is a 3-layer MLP, where $d_T$ is the CLIP embedding dimension, and $d$ is the DINO embedding dimension.
Note that we always align the CLIP text encoder to a DINO encoder of the same size (base or large).
We train the alignment bridge $g_\phi$ using the InfoNCE loss from \cref{eq:alignment-loss} on CC3M or ImageNet-Captions. We use a fixed temperature $\tau = 0.07$,
the \texttt{AdamW} \citep{loshchilov2019adamw} optimizer, weight decay $0.05$,
and a learning rate of \num{3e-4} for all ViT backbones, except for ViT-B on ImageNet-Captions, where we use \num{1e-4}. We use a cosine learning-rate schedule with $500$ warmup steps.

Given the aligned model, we train the CBM with the hyperparameters presented in \cref{tab:supp-cbm-dino} and \cref{tab:supp-cbm-clip}, using the \texttt{Adam} optimizer \citep{kingma2015adam}.

\sisetup{
  scientific-notation = true,
  output-exponent-marker = \mathrm{e},
  table-number-alignment = center
}
\begin{table}[p]
\caption{Encoder architectures involved in training the alignment bridge $g_\phi$.}
\label{tab:supp-architecture}
\centering
\scriptsize
\setlength{\tabcolsep}{9pt}
\renewcommand{\arraystretch}{1.05}
\begin{tabular}{@{} l l l c @{}}
\toprule
\textbf{Encoder} & \textbf{Dataset} & \textbf{Architecture} & \textbf{Dimension} \\
\midrule
\multirow{2}{*}{CLIP} & \multirow{2}{*}{N/A}
  & ViT-L & 768 \\
  & 
  & ViT-B  & 512 \\
\multirow{2}{*}{DINOv3} & \multirow{2}{*}{CC3M/ImageNet-Captions}
  & ViT-L & 1024 \\
  & 
  & ViT-B & 768 \\
\multirow{2}{*}{DINOv2} & \multirow{2}{*}{CC3M/ImageNet-Captions}
  & ViT-L  & 1024 \\
  & 
  & ViT-B & 768 \\
\bottomrule
\end{tabular}
\end{table}

\begin{table}[p]
\centering
\caption{Hyperparameters used for training \METHODNAME on different benchmarks.}
\label{tab:supp-cbm-dino}

\scriptsize
\setlength{\tabcolsep}{6pt}
\renewcommand{\arraystretch}{1.15}

\begin{tabular}{
  @{} l
  l
  c
  S[table-format=1e-1]
  S[table-format=1e-1]
  S[table-format=1e-1]
  S[table-format=1e-1]
  @{}
}
\toprule
& & & \multicolumn{2}{c}{\textbf{DINOv2}} & \multicolumn{2}{c}{\textbf{DINOv3}} \\
\cmidrule(lr){4-5} \cmidrule(lr){6-7}
\textbf{Dataset} & \textbf{Bridge dataset} & \textbf{Model} & {\textbf{LR}} & {\textbf{Weight decay}} & {\textbf{LR}} & {\textbf{Weight decay}} \\
\midrule

\multirow{4}{*}{CIFAR-10}
  & \multirow{2}{*}{ImageNet-Captions} & ViT-B & 5e-5 & 5e-5 & 5e-4 & 5e-5 \\
  &                                    & ViT-L & 5e-4 & 5e-5 & 5e-4 & 1e-4 \\
  & \multirow{2}{*}{CC3M}              & ViT-B & 5e-4 & 0    & 5e-4 & 0    \\
  &                                    & ViT-L & 5e-5 & 1e-4 & 5e-4 & 1e-4 \\
\addlinespace[4pt]

\multirow{4}{*}{CIFAR-100}
  & \multirow{2}{*}{ImageNet-Captions} & ViT-B & 1e-5 & 1e-4 & 5e-5 & 0    \\
  &                                    & ViT-L & 1e-5 & 5e-5 & 1e-5 & 1e-4 \\
  & \multirow{2}{*}{CC3M}              & ViT-B & 1e-5 & 5e-5 & 1e-5 & 1e-4 \\
  &                                    & ViT-L & 1e-5 & 0    & 1e-5 & 1e-4 \\
\addlinespace[4pt]

\multirow{4}{*}{CUB-200}
  & \multirow{2}{*}{ImageNet-Captions} & ViT-B & 1e-4 & 1e-4 & 1e-4 & 5e-5 \\
  &                                    & ViT-L & 1e-4 & 5e-5 & 1e-4 & 0    \\
  & \multirow{2}{*}{CC3M}              & ViT-B & 1e-4 & 1e-4 & 1e-4 & 0    \\
  &                                    & ViT-L & 5e-4 & 1e-4 & 1e-4 & 0    \\
\addlinespace[4pt]

\multirow{4}{*}{AwA2}
  & \multirow{2}{*}{ImageNet-Captions} & ViT-B & 5e-4 & 5e-5 & 5e-4 & 5e-5 \\
  &                                    & ViT-L & 5e-4 & 5e-5 & 1e-4 & 5e-5 \\
  & \multirow{2}{*}{CC3M}              & ViT-B & 5e-4 & 1e-4 & 5e-4 & 1e-4 \\
  &                                    & ViT-L & 5e-4 & 0    & 5e-4 & 1e-4 \\
\addlinespace[4pt]

\multirow{4}{*}{ImageNet-1k}
  & \multirow{2}{*}{ImageNet-Captions} & ViT-B & 5e-6 & 1e-4 & 1e-5 & 1e-4 \\
  &                                    & ViT-L & 5e-6 & 1e-4 & 5e-6 & 1e-4 \\
  & \multirow{2}{*}{CC3M}              & ViT-B & 5e-6 & 1e-4 & 5e-6 & 1e-4 \\
  &                                    & ViT-L & 5e-6 & 1e-4 & 5e-6 & 1e-4 \\
\addlinespace[4pt]

\multirow{4}{*}{Places365}
  & \multirow{2}{*}{ImageNet-Captions} & ViT-B & 5e-5 & 5e-5 & 1e-5 & 5e-5 \\
  &                                    & ViT-L & 1e-5 & 0    & 1e-5 & 0    \\
  & \multirow{2}{*}{CC3M}              & ViT-B & 5e-6 & 0    & 1e-5 & 0    \\
  &                                    & ViT-L & 1e-5 & 0    & 1e-5 & 1e-4 \\
\bottomrule
\end{tabular}
\end{table}

\begin{table}[p]
\centering
\caption{Hyperparameters used for training the CLIP-CBM baseline on different benchmarks.}
\label{tab:supp-cbm-clip}
\scriptsize
\setlength{\tabcolsep}{6pt}
\renewcommand{\arraystretch}{1.15}

\begin{tabular}{
  @{} l
  c
  S[table-format=1e-1]
  S[table-format=1e-1]
  @{}
}
\toprule
\textbf{Dataset} & \textbf{Model} & {\textbf{LR}} & {\textbf{Weight decay}} \\
\midrule

\multirow{2}{*}{CIFAR-10}
  & CLIP-B & 5e-4 & 0    \\
  & CLIP-L & 5e-4 & 5e-5 \\
\addlinespace[4pt]

\multirow{2}{*}{CIFAR-100}
  & CLIP-B & 1e-4 & 5e-5 \\
  & CLIP-L & 5e-5 & 5e-5 \\
\addlinespace[4pt]

\multirow{2}{*}{CUB-200}
  & CLIP-B & 5e-4 & 5e-5 \\
  & CLIP-L & 5e-4 & 1e-4 \\
\addlinespace[4pt]

\multirow{2}{*}{AwA2}
  & CLIP-B & 5e-4 & 5e-5 \\
  & CLIP-L & 5e-4 & 1e-4 \\
\addlinespace[4pt]

\multirow{2}{*}{ImageNet-1k}
  & CLIP-B & 5e-6 & 1e-4 \\
  & CLIP-L & 5e-6 & 1e-4 \\
\addlinespace[4pt]

\multirow{2}{*}{Places365}
  & CLIP-B & 1e-5 & 0 \\
  & CLIP-L & 1e-5 & 0 \\
\bottomrule
\end{tabular}
\end{table}

\newpage
All experiments were run on NVIDIA Grace-Hopper GH200 GPUs, with a single GPU per experiment. Training the alignment bridge (projector) takes up to 4 GPU-hours per model variant (ViT-B and ViT-L, trained on CC3M or ImageNet-Captions). Training the CBM classifier on top of pre-extracted features takes up to 2 GPU-hours per run, with the largest case being DINOv3-L on Places365. Evaluation runs (zero-shot and CBM inference) complete within 1 GPU-hour.

\section{Dataset ablation on training the bridge}\label{sec:ImageNet-captions}
In the main paper we trained the bridge $g_\phi$ on CC3M \citep{sharma2018conceptual}; here we ablate the effect of the bridge training data by showing results for the bridge trained on ImageNet-Captions \citep{imagenet-captions}.

The results in \cref{tab:cls-acc-incaptions} show that the alignment bridge $g_\phi$ trained on ImageNet-Captions is sufficient for high performance on the concept bottleneck benchmarks, and in many cases even outperforms the CC3M alignment bridge.
This is despite CC3M having around $2.9$ million training samples\footnote{Our copy has $2{,}905{,}954$ training samples, as some of the web links of the original $3$M dataset are now broken.} while ImageNet-Captions has only $448{,}896$.

These results are not entirely surprising, as the samples in ImageNet-Captions are closer in distribution to all the benchmark datasets than CC3M is, with the exception of Places365.
In particular, the ImageNet-Captions training data is a subset of the original ImageNet dataset.
ImageNet, CUB, CIFAR, and Animals with Attributes 2 all comprise images with a similar object-centric composition and object classes.
Therefore, we would expect \METHODNAME to have good performance with ImageNet-Captions training.
On the other hand, Places365 is a scene classification dataset rather than an object/subject classification dataset, and contains images of cluttered indoor scenes or busy outdoor scenes without a clear object.
Nevertheless, \METHODNAME performs similarly for both CC3M and ImageNet-Captions training on Places365, with only minor differences for the different encoders.

However, training $g_\phi$ on ImageNet-Captions might give \METHODNAME an advantage over CLIP-CBM because the bridge is trained on data that is more in-distribution.
Therefore, we chose to report the results for \METHODNAME trained on CC3M in the main paper, for a fairer comparison.

In conclusion, \METHODNAME has consistent performance across different training data for the alignment bridge, but we chose CC3M due to its larger coverage and lower risk of being in-distribution. 

\begin{table}[h]
    \centering
    \footnotesize
    \caption{Comparison of \METHODNAME where the alignment bridge $g_\phi$ has been pretrained on ImageNet-Captions \citep{imagenet-captions} or CC3M \citep{sharma2018conceptual}.
    \METHODNAME performs similarly for both datasets with minor differences and outperforms CLIP-CBM by a much larger margin.
    }
    \label{tab:cls-acc-incaptions}
    \begin{tblr}{
      colspec={lllcccccccccccc},
      colsep=1.5pt,
      stretch=0,
      column{3}={rightsep=5pt},
      column{10}={leftsep=5pt},
    }
    \toprule
    & & & \SetCell[c=6]{c} ViT-B &&&&&& \SetCell[c=6]{c} ViT-L \\
    \cmidrule[r]{4-9}
    \cmidrule[l]{10-15}
    Method & Vis. Enc. & $g_\phi$ data & IN1k & CUB & Cif100 & Cif10 & Places & AwA2 & IN1k & CUB & Cif100 & Cif10 & Places & AwA2 \\
    \midrule
    CLIP-CBM & CLIP & N/A
      & 79.09 & 76.91 & 81.59 & 95.37 & 55.08 & 95.34
      & 83.81 & 82.97 & 87.05 & 97.82 & 55.65 & 97.12 \\
    \METHODNAME & DINOv2 & IN-captions
      & 82.99 & 88.71 & 90.72 & 98.40 & 54.54 & 97.73
      & 85.02 & 89.30 & 93.30 & 99.06 & 54.88 & 97.85 \\
    & & CC3M
      & 83.69 & 88.38 & 90.63 & 98.41 & 54.39 & 97.59
      & 85.32 & 88.45 & 93.42 & 99.23 & 54.66 & 97.81 \\
    & DINOv3 & IN-captions
      & 84.21 & 88.70 & 90.66 & 98.42 & 55.45 & 97.73
      & 86.72 & 89.26 & 93.31 & 99.06 & 56.04 & 97.84 \\
    & & CC3M
      & 84.05 & 88.47 & 90.63 & 98.40 & 55.90 & 97.62
      & 86.52 & 88.42 & 93.43 & 99.24 & 56.37 & 97.81 \\
    \bottomrule
    \end{tblr}%
\end{table}

\section{Linear probe on frozen features}\label{app:linear-probe}
To separate the contribution of the vision encoder from that of the concept bottleneck, we train a linear probe on the frozen representation of each encoder, using the same datasets and splits as the CBM experiments in \cref{tab:cls-acc}.
For CLIP we report features both before and after the language projection step. 
SigLIP and BLIP-2 are reported in their aligned space. 
For DINOv2 and DINOv3 we probe the \texttt{CLS} token directly.
The pre-projection CLIP features outperform the aligned features in 11 of the 12 dataset-architecture combinations, though the margin never exceeds 0.60 points.

\begin{table}[tb]
    \centering
    \footnotesize
    \caption{Linear probe on frozen vision features. Top-1 accuracy (\%) for both base and large ViT architectures. BLIP-2 is reported at ViT-L only, as no ViT-B checkpoint is available.}
    \label{tab:linear-probe}
    \resizebox{\linewidth}{!}{%
    \begin{tblr}{
      colspec={lcccccccccccc},
      colsep=2pt,
      stretch=0,
      column{1}={rightsep=10pt},
      column{8}={leftsep=5pt},
    }
    \toprule
    & \SetCell[c=6]{c} ViT-B &&&&&& \SetCell[c=6]{c} ViT-L \\
    \cmidrule[r]{2-7}
    \cmidrule[l]{8-13}
    Encoder & IN1k & CUB & Cif100 & Cif10 & Places & AwA2 & IN1k & CUB & Cif100 & Cif10 & Places & AwA2 \\
    \midrule
    CLIP (aligned) \citep{radford2021clip}
      & 79.55 & 80.98 & 82.16 & 95.87 & 55.10 & 96.90
      & 84.20 & 85.69 & 87.07 & 98.11 & 55.86 & 97.92 \\
    CLIP (encoder) \citep{radford2021clip}
      & 80.15 & 81.46 & 82.74 & 96.09 & 55.64 & 96.85
      & 84.46 & 85.92 & 87.46 & 98.18 & 56.44 & 98.05 \\
    SigLIP \citep{zhai2023siglip}
      & 83.18 & 82.59 & 83.69 & 96.05 & 56.18 & 96.97
      & 85.94 & 85.61 & 89.36 & 98.13 & 57.13 & 98.04 \\
    BLIP-2 \citep{li2023blip2}
      & -- & -- & -- & -- & -- & --
      & 81.87 & 73.32 & 86.63 & 97.83 & 55.37 & 97.39 \\
    DINOv2 \citep{oquab2024dinov2}
      & 84.54 & \textbf{90.78} & \textbf{91.50} & \textbf{98.90} & 55.45 & \textbf{98.17}
      & 86.24 & 91.20 & \textbf{93.98} & \textbf{99.32} & 55.51 & 98.30 \\
    DINOv3 \citep{simeoni2025dinov3}
      & \textbf{84.93} & 90.51 & 90.83 & 98.54 & \textbf{56.68} & 98.05
      & \textbf{87.00} & \textbf{91.68} & 93.96 & 99.30 & \textbf{57.36} & \textbf{98.37} \\
    \bottomrule
    \end{tblr}}%
\end{table}

Comparing each backbone's concept bottleneck model against its linear probe isolates the effect of the bottleneck itself, as reported in \cref{tab:bottleneck-cost}.
The effect is small and of the same order for every backbone, so \METHODNAME constrains the DINO encoders as much as the standard bottleneck constrains CLIP.
The effect is largest on CUB, but the improvement from using a more discriminative model is preserved:
DINOv3 outperforms CLIP by $5.99$ points with the linear probe, and \METHODNAME/DINOv3 outperforms the CLIP baseline by $5.45$ points after the bottleneck for ViT-L.

\begin{table}[tb]
    \centering
    \footnotesize
    \caption{Effect of the concept bottleneck for the ViT-L architecture, measured as each backbone's CBM accuracy (\cref{tab:cls-acc}) minus its linear probe accuracy (\cref{tab:linear-probe}), in percentage points. Negative values indicate that the bottleneck reduces accuracy relative to the probe. CLIP is compared against its aligned probe, which is the configuration used by CLIP-based CBMs.}
    \label{tab:bottleneck-cost}
    \begin{tblr}{
      colspec={lcccccc},
      colsep=4pt,
      stretch=0,
      column{1}={rightsep=10pt},
    }
    \toprule
    Backbone & IN1k & CUB & Cif100 & Cif10 & Places & AwA2 \\
    \midrule
    CLIP \citep{radford2021clip}      & -0.39 & -2.72 & -0.02 & -0.29 & -0.21 & -0.80 \\
    SigLIP \citep{zhai2023siglip}     & -0.14 & -1.95 & -0.68 & -0.24 & -0.14 & -0.63 \\
    BLIP-2 \citep{li2023blip2}        & -0.46 & -4.51 & -0.60 & -0.20 & -0.21 & -0.94 \\
    DINOv2 \citep{oquab2024dinov2}    & -0.92 & -2.75 & -0.56 & -0.09 & -0.85 & -0.49 \\
    DINOv3 \citep{simeoni2025dinov3}  & -0.48 & -3.26 & -0.53 & -0.06 & -0.99 & -0.56 \\
    \bottomrule
    \end{tblr}%
\end{table}

\section{Label Ambiguity}\label{sec:label-abiguity}
Here we analyze \textit{incorrectly} predicted images that were deemed ambiguous by \METHODNAME for ImageNet-1k. By ambiguous, we mean that the true class was the second-highest prediction. This allows us to observe a form of label ambiguity in ImageNet-1k, where classes are semantically so close to each other (e.g., ``wall clock'' vs.\ ``analog clock'') that the ambiguity does \textit{not} affect interpretability, but still leads to an incorrect prediction and reduces performance. We note here that label ambiguity is \textit{not} equivalent to a fine-grained classification task, since in the latter, we assume there are differentiating concepts that discriminate one fine-grained class from another. In \cref{fig:label_ambiguity}, we show that the concepts encoded are relatively \textit{similar} across the two classes, despite the incorrect prediction. This raises an interesting point with regard to dataset design---if datasets are general and diverse, but the labels are ambiguous, general and diverse concept sets may not be sufficient for \textit{discriminative} capability, but may be satisfactory for interpretability. We leave a further analysis of this phenomenon for future work.

\definecolor{barcolor}{RGB}{210, 100, 80}   %
\definecolor{predcolor}{RGB}{180, 60, 50}   %
\definecolor{gtcolor}{RGB}{50, 140, 50}     %

\newcommand{\conceptbar}[4]{%
  \pgfmathsetmacro{\barratio}{(#2 - #4) / (#3 - #4)}%
  \setlength{\barwidth}{\barratio\linewidth}%
  \setlength{\barwidth}{0.88\barwidth}%
  \begin{tikzpicture}[baseline]
    \fill[clipblue] (0,0) rectangle (\barwidth, 0.32cm);
    \node[white, font=\tiny, anchor=west] at (0.0cm, 0.19cm) {#1};
    \node[font=\tiny, anchor=west] at (\barwidth, 0.19cm) {#2};
  \end{tikzpicture}
}

\newcommand{\imagecol}[5]{%
  \begin{minipage}[t]{0.24\linewidth}
    \raggedright
    {\scriptsize\color{gtcolor}{#2}}\\[2pt]
    #1\\[2pt]
    #5\\[0pt]
    {\scriptsize\color{predcolor}{#3}}
  \end{minipage}
}

\begin{figure}[tb]
\centering
\setlength{\tabcolsep}{1pt}

\imagecol{\includegraphics[width=\linewidth, height=2cm, keepaspectratio=false]{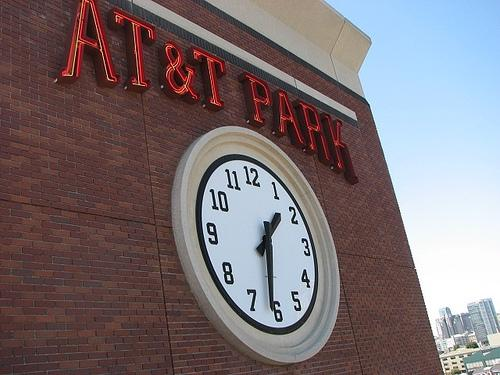}}{Wall clock}{Analog clock}{}{%
  \conceptbar{time}{2.52}{2.60}{1.00}\\[2pt]
  \conceptbar{timekeeping}{2.48}{2.60}{1.00}\\[2pt]
  \conceptbar{timepiece}{2.26}{2.60}{1.00}\\[2pt]
  \conceptbar{countdown}{2.20}{2.60}{1.00}\\[2pt]
  \conceptbar{alarm}{2.16}{2.60}{1.00}%
}%
\hfill
\imagecol{\includegraphics[width=\linewidth, height=2cm, keepaspectratio=false]{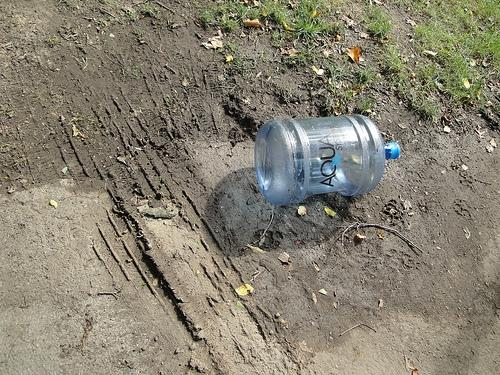}}{Water jug}{Water bottle}{}{%
  \conceptbar{glass or plastic bottle}{1.34}{1.4}{-0.5}\\[2pt]
  \conceptbar{water filter}{0.82}{1.4}{-0.5}\\[2pt]
  \conceptbar{large container}{0.80}{1.4}{-0.5}\\[2pt] %
  \conceptbar{small bottle}{0.78}{1.4}{-0.5}\\[2pt]
  \conceptbar{water}{0.74}{1.4}{0}%
}%
\hfill
\imagecol{\includegraphics[width=\linewidth, height=2cm, keepaspectratio=false]{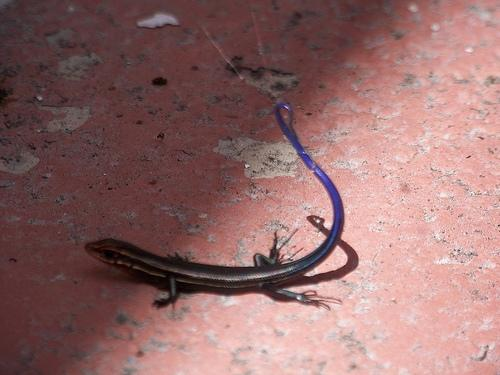}}{Alligator lizard}{Whiptail lizard}{}{%
  \conceptbar{a lizard}{1.02}{1.1}{-0.2}\\[2pt]
  \conceptbar{whiptail lizard}{0.86}{1.1}{-0.2}\\[2pt]
  \conceptbar{lizard-like body}{0.77}{1.1}{-0.2}\\[2pt]
  \conceptbar{iguana}{0.58}{1.1}{-0.2}\\[2pt]
  \conceptbar{tetrapod}{0.54}{1.1}{-0.2}%
}%
\hfill
\imagecol{\includegraphics[width=\linewidth, height=2cm, keepaspectratio=false]{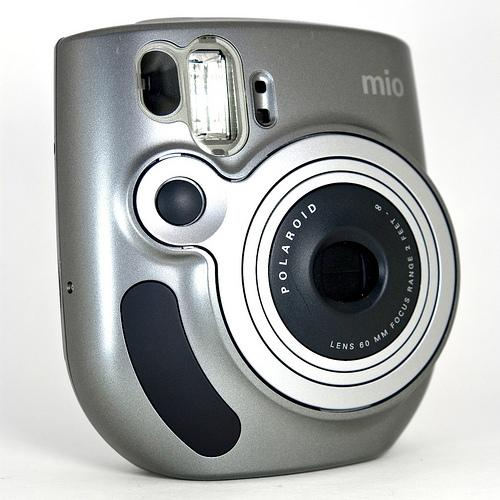}}{Polaroid camera}{Reflex camera}{}{%
  \conceptbar{a camera}{1.54}{1.6}{-0.5}\\[2pt]
  \conceptbar{two lenses side-by-side}{1.20}{1.6}{-0.5}\\[2pt]
  \conceptbar{a photographer}{1.04}{1.6}{-0.5}\\[2pt]
  \conceptbar{security cameras}{0.87}{1.6}{-0.5}\\[2pt]
  \conceptbar{camera case}{0.79}{1.6}{-0.5}%
}%

\caption{Examples of incorrect predictions by \METHODNAME on ImageNet-1k. The green text is the correct label, and the red text is the predicted label. The strongly activating concepts (in horizontal bars) represent the same object and, as such, exhibit label ambiguity.}
\label{fig:label_ambiguity}
\end{figure}

\section{Impact of concept vocabulary}\label{app:vocabulary}
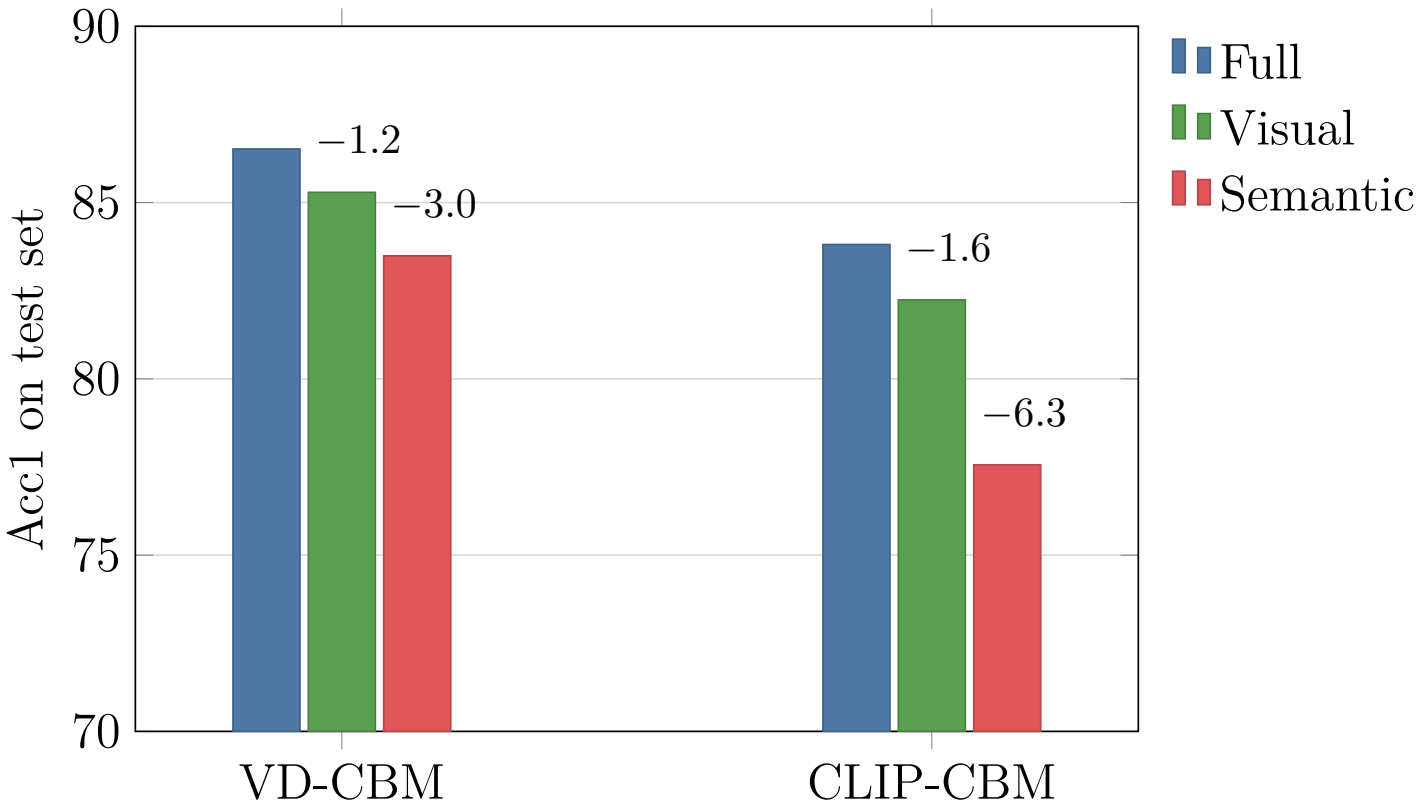
\begin{figure}[h]
\centering
\resizebox{0.6\linewidth}{!}{\definecolor{colFull}{HTML}{4e79a7}
\definecolor{colVisual}{HTML}{59a14f}
\definecolor{colSemantic}{HTML}{e15759}

\begin{tikzpicture}
\pgfplotsset{
    every axis/.append style={
        width=10cm,
        height=7.5cm,
        ylabel={Acc\@1 on test set},
        label style={font=\large},
        tick label style={font=\large},
        legend style={
            font=\large,
            at={(1.02,1)},
            anchor=north west,
            draw=none,
            row sep=2pt,
            legend cell align={left},
        },
        ymin=70, ymax=90,
        ymajorgrids=true,
        xmajorgrids=false,
        grid style={gray!30},
        bar width=16pt,
        enlarge x limits=0.35,
        xtick=data,
        symbolic x coords={VD-CBM, CLIP-CBM},
        nodes near coords,
        every node near coord/.append style={
            anchor=south,
            yshift=5pt,
            xshift=4pt,
        },
    },
}

\begin{axis}[
    ybar,
]

\addplot[
    fill=colFull, draw=colFull!80!black,
    point meta=explicit symbolic,
    every node near coord/.append style={text=black},
] coordinates {
    (VD-CBM, 86.52) []
    (CLIP-CBM,   83.81) []
};

\addplot[
    fill=colVisual, draw=colVisual!80!black,
    point meta=explicit symbolic,
    every node near coord/.append style={text=black},
] coordinates {
    (VD-CBM, 85.29) [$-1.2$]
    (CLIP-CBM,   82.24) [$-1.6$]
};

\addplot[
    fill=colSemantic, draw=colSemantic!80!black,
    point meta=explicit symbolic,
    every node near coord/.append style={text=black},
] coordinates {
    (VD-CBM, 83.49) [$-3.0$]
    (CLIP-CBM,   77.56) [$-6.3$]
};

\legend{Full, Visual, Semantic}

\end{axis}
\end{tikzpicture}}
\caption{Top-1 accuracy drop when constructing concept sets of purely visual concepts and purely semantic concepts. DINO's representations are more robust to both visual and semantic concept sets. We report results for ViT-L/14.}
\label{fig:concept-ablation}
\end{figure}

The tendency to believe that visual and semantic feature understanding are mutually exclusive is strong, but multimodal alignment calls for a more nuanced view.
We create two filtered concept sets from the original ImageNet concept set: in the first, we keep only the \textit{visual} concepts, and in the second, only the \textit{semantic} concepts.
This yields 650 and 250 concepts, respectively.
We then measure how much performance drops for \METHODNAME compared to the CLIP-based CBM.
The results are presented in \cref{fig:concept-ablation}.
The overall performance drop can be attributed to the small size of the filtered concept sets (down from the original 4,751 concepts for ImageNet).
DINO's performance drops are consistently lower than CLIP's, \textit{regardless} of whether the concepts are \textit{visual} or \textit{semantic}.
Beyond demonstrating DINO's robustness compared to CLIP, this shows that visual and semantic information in aligned representation spaces is not mutually exclusive.
A deeper investigation is left for future work.

\section{Cross-modal and intra-modal retrieval}\label{app:retrieval}
We evaluate how well the learned bridge places CLIP text embeddings in DINO's image space using $k$-nearest-neighbor retrieval.
We report top-1 and top-5 accuracy for image-to-text (I2T) retrieval, precision@10 (P@10) for text-to-image (T2I) retrieval, and Purity@10 for intra-modal (image-to-image) retrieval.
The results are presented in \cref{tab:cross-modal}.
CLIP is better at cross-modal retrieval, which is what it was trained for, while \METHODNAME is better at intra-modal retrieval: it measures similarity among images more accurately than CLIP.

\begin{table}[h]
\centering
\footnotesize
\caption{Cross-modal and intra-modal retrieval for \METHODNAME and CLIP ViT-L/14. CLIP performs better on cross-modal retrieval, which it was explicitly trained for, while \METHODNAME performs better on intra-modal retrieval.}
\label{tab:cross-modal}
\begin{tblr}{
    colspec={lcc},
    colsep=2pt,
    stretch=0
}
\toprule
Metric & \METHODNAME & CLIP \\
\midrule
I2T Top-1      & 60.8\% & \textbf{71.2}\% \\
I2T Top-5      & 87.6\% & 91.9\% \\
T2I P@10       & 58.3\% & \textbf{78.3}\% \\
WM Purity@10   & \textbf{73.3}\% & 59.1\% \\
\bottomrule
\end{tblr}
\end{table}

\section{Intra-modal Retrieval}
\label{sec:intra-modal}

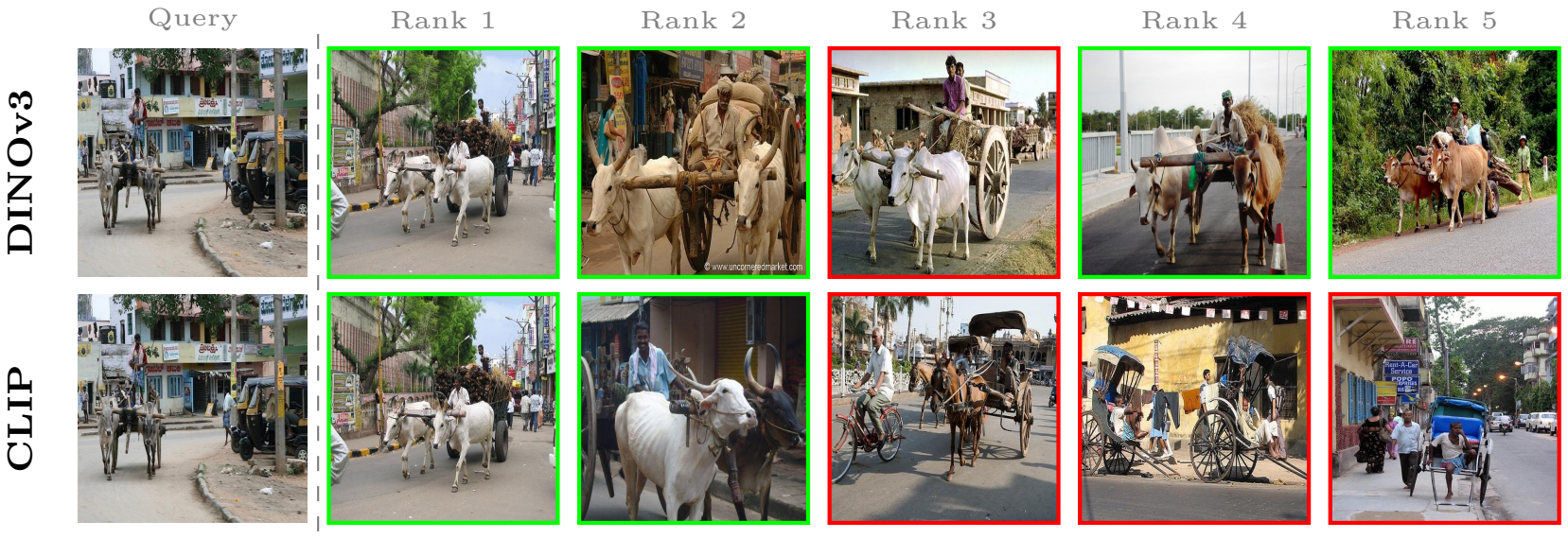
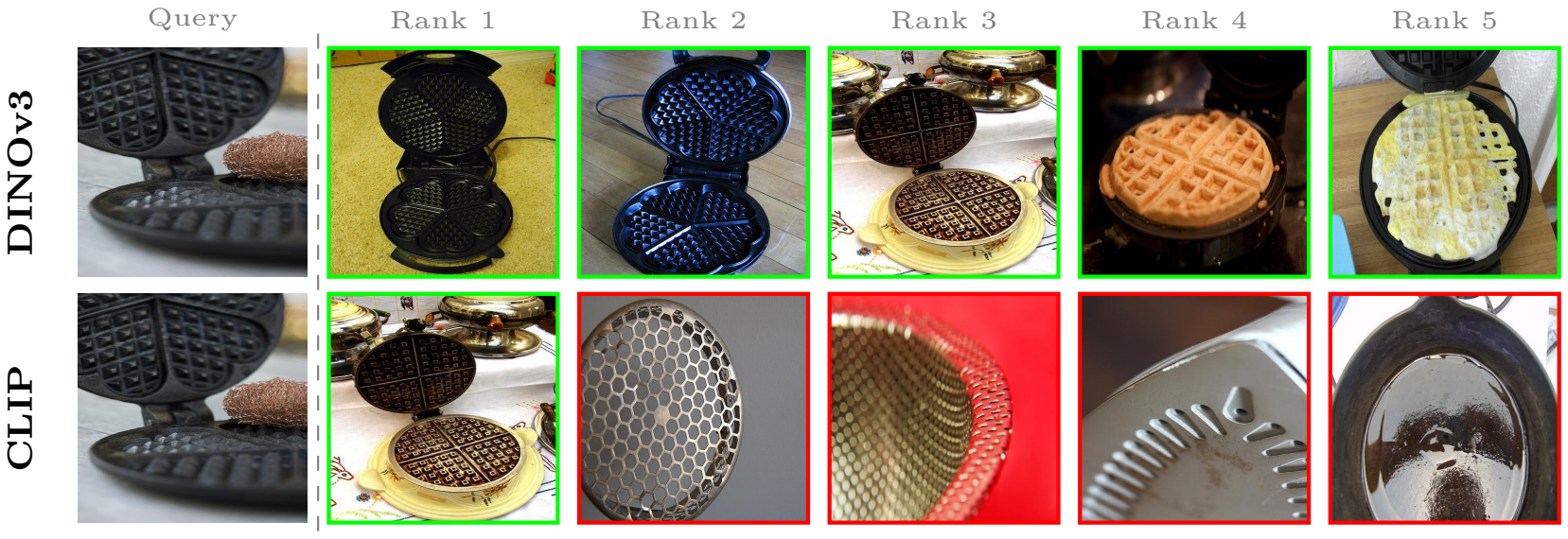
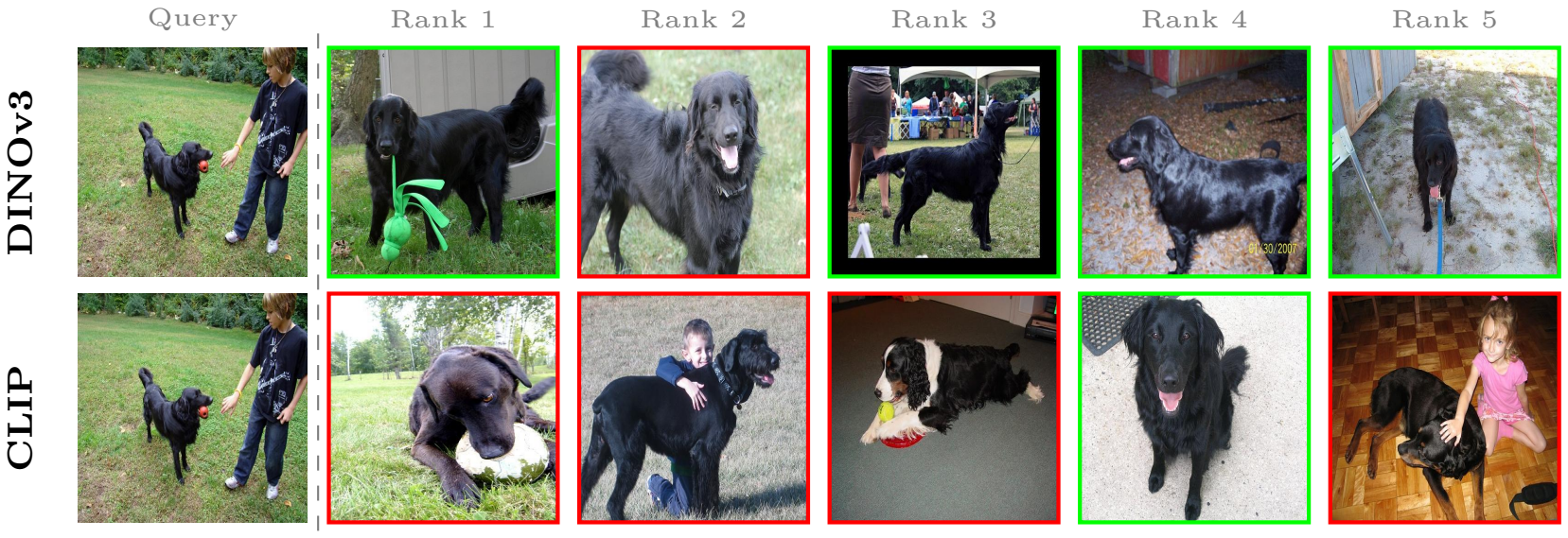
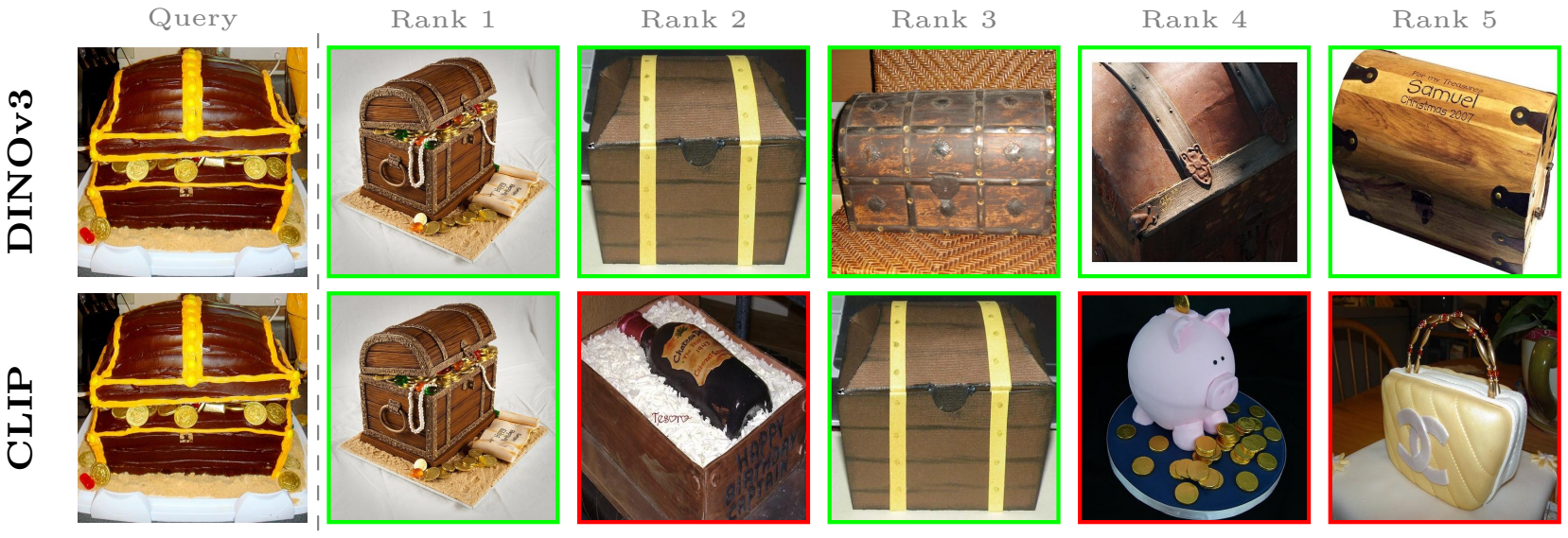
\begin{figure}[p]
\centering

\begin{subfigure}{\textwidth}
\centering
\begin{tikzpicture}[
    imgnode/.style={inner sep=0pt, outer sep=0pt},
    rlbl/.style={font=\scriptsize\bfseries, rotate=90, anchor=south, xshift=-2pt},
    clbl/.style={font=\tiny, text=gray},
]
    \pgfmathsetmacro{\imgw}{1.6}
    \pgfmathsetmacro{\xstep}{1.75}
    \pgfmathsetmacro{\ystep}{1.72}

    \node[clbl] at (0, \imgw/2+0.2) {Query};
    \foreach \r in {1,...,5} {
        \node[clbl] at (\r*\xstep, \imgw/2+0.2) {Rank \r};
    }

    \node[rlbl] at (-1.0, 0) {DINOv3};
    \node[imgnode] at (0, 0)
        {\includegraphics[width=\imgw cm, height=\imgw cm]{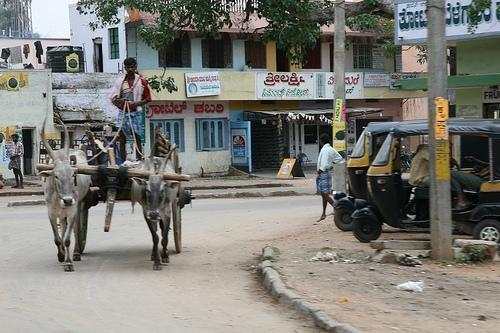}};
    \node[imgnode] at (1*\xstep, 0)
        {\includegraphics[width=\imgw cm, height=\imgw cm]{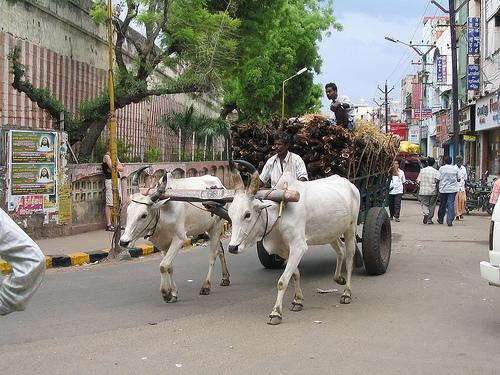}};
    \node[imgnode] at (2*\xstep, 0)
        {\includegraphics[width=\imgw cm, height=\imgw cm]{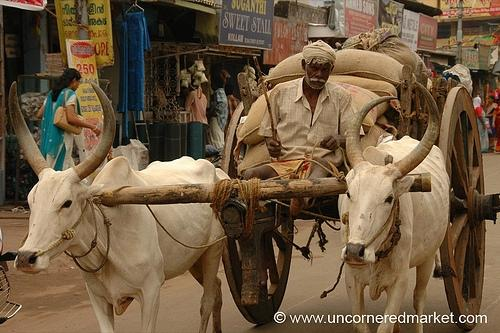}};
    \node[imgnode] at (3*\xstep, 0)
        {\includegraphics[width=\imgw cm, height=\imgw cm]{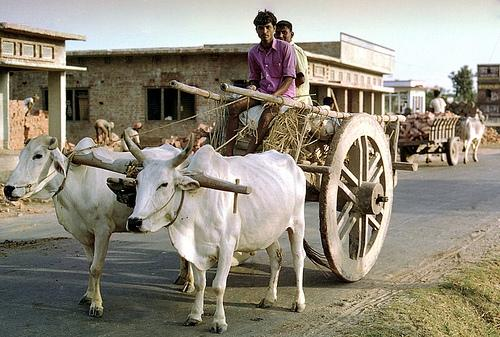}};
    \node[imgnode] at (4*\xstep, 0)
        {\includegraphics[width=\imgw cm, height=\imgw cm]{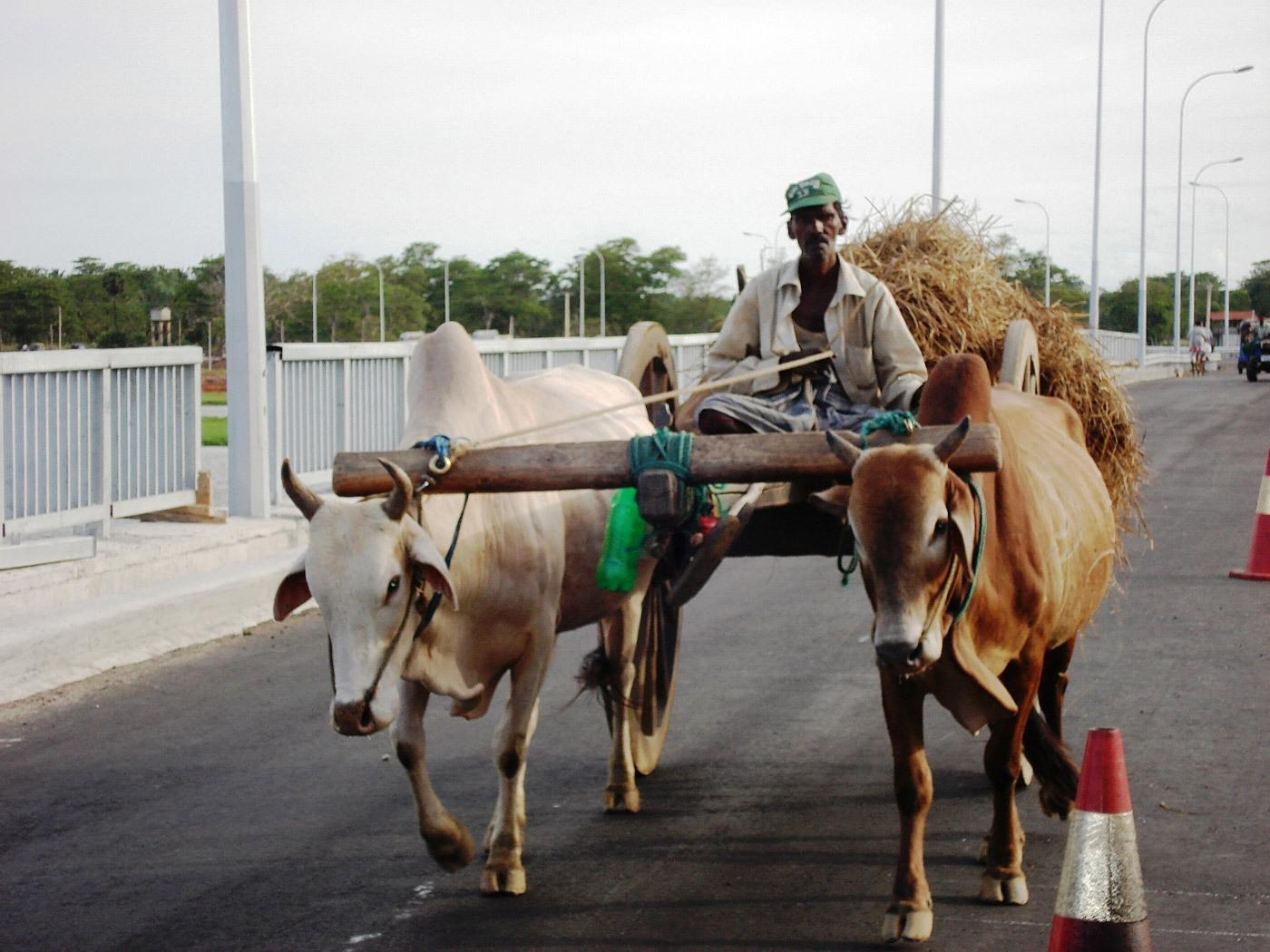}};
    \node[imgnode] at (5*\xstep, 0)
        {\includegraphics[width=\imgw cm, height=\imgw cm]{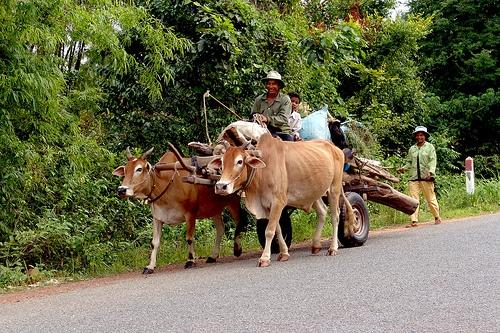}};

    \foreach \i in {1,2,4,5} {
        \draw[green, thick] (\i*\xstep - \imgw/2, \imgw/2) rectangle (\i*\xstep + \imgw/2, -\imgw/2);
    }
    \draw[red, thick] (3*\xstep - \imgw/2, \imgw/2) rectangle (3*\xstep + \imgw/2, -\imgw/2);

    \node[rlbl] at (-1.0, -\ystep) {CLIP};
    \node[imgnode] at (0, -\ystep)
        {\includegraphics[width=\imgw cm, height=\imgw cm]{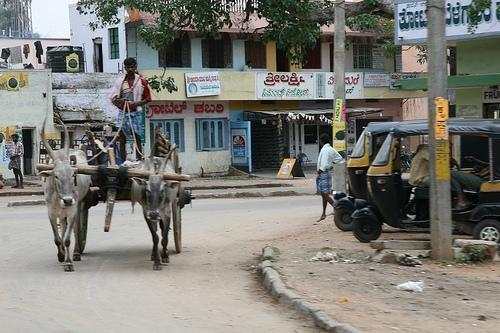}};
    \node[imgnode] at (1*\xstep, -\ystep)
        {\includegraphics[width=\imgw cm, height=\imgw cm]{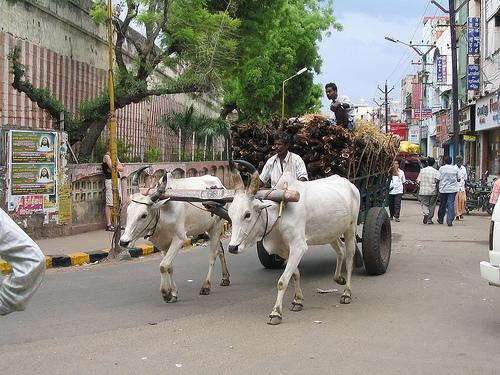}};
    \node[imgnode] at (2*\xstep, -\ystep)
        {\includegraphics[width=\imgw cm, height=\imgw cm]{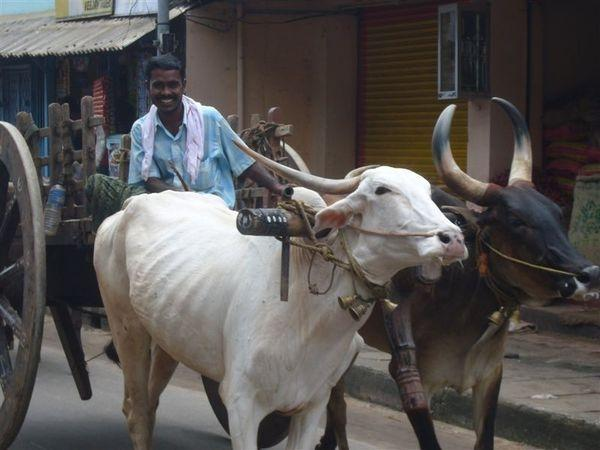}};
    \node[imgnode] at (3*\xstep, -\ystep)
        {\includegraphics[width=\imgw cm, height=\imgw cm]{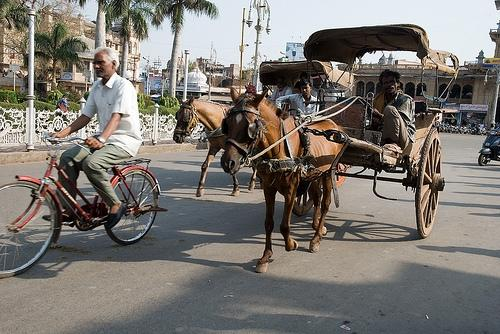}};
    \node[imgnode] at (4*\xstep, -\ystep)
        {\includegraphics[width=\imgw cm, height=\imgw cm]{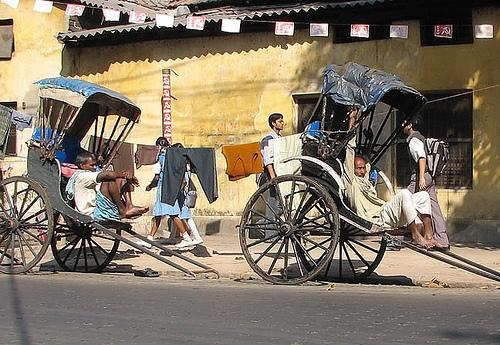}};
    \node[imgnode] at (5*\xstep, -\ystep)
        {\includegraphics[width=\imgw cm, height=\imgw cm]{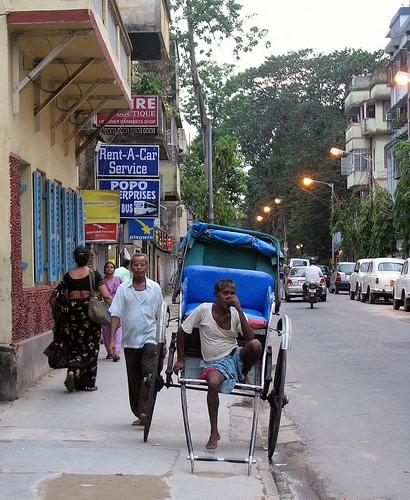}};

    \foreach \i in {1,2} {
        \draw[green, thick] (\i*\xstep - \imgw/2, -\ystep + \imgw/2) rectangle (\i*\xstep + \imgw/2, -\ystep - \imgw/2);
    }
    \foreach \i in {3,4,5} {
        \draw[red, thick] (\i*\xstep - \imgw/2, -\ystep + \imgw/2) rectangle (\i*\xstep + \imgw/2, -\ystep - \imgw/2);
    }

    \draw[gray, dashed, thin]
        (0.5*\xstep, \imgw/2+0.1) -- (0.5*\xstep, -\ystep - \imgw/2 - 0.1);
\end{tikzpicture}
\caption{Class: Oxcart}
\label{fig:cross-modal-006717}
\end{subfigure}

\vspace{0.1em}

\begin{subfigure}{\textwidth}
\centering
\begin{tikzpicture}[
    imgnode/.style={inner sep=0pt, outer sep=0pt},
    rlbl/.style={font=\scriptsize\bfseries, rotate=90, anchor=south, xshift=-2pt},
    clbl/.style={font=\tiny, text=gray},
]
    \pgfmathsetmacro{\imgw}{1.6}
    \pgfmathsetmacro{\xstep}{1.75}
    \pgfmathsetmacro{\ystep}{1.72}

    \node[clbl] at (0, \imgw/2+0.2) {Query};
    \foreach \r in {1,...,5} {
        \node[clbl] at (\r*\xstep, \imgw/2+0.2) {Rank \r};
    }

    \node[rlbl] at (-1.0, 0) {DINOv3};
    \node[imgnode] at (0, 0)
        {\includegraphics[width=\imgw cm, height=\imgw cm]{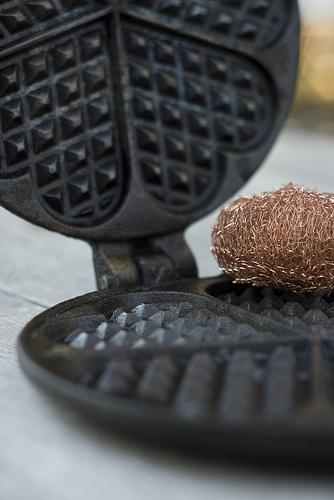}};
    \node[imgnode] at (1*\xstep, 0)
        {\includegraphics[width=\imgw cm, height=\imgw cm]{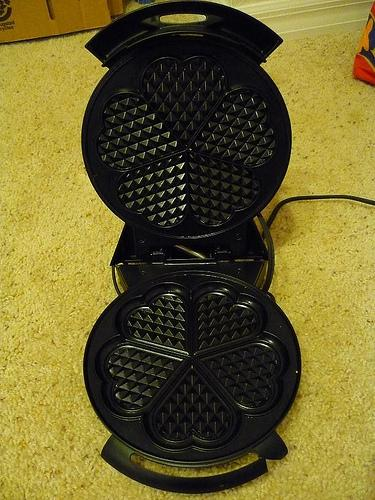}};
    \node[imgnode] at (2*\xstep, 0)
        {\includegraphics[width=\imgw cm, height=\imgw cm]{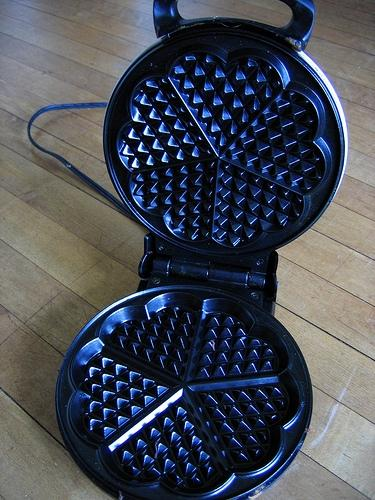}};
    \node[imgnode] at (3*\xstep, 0)
        {\includegraphics[width=\imgw cm, height=\imgw cm]{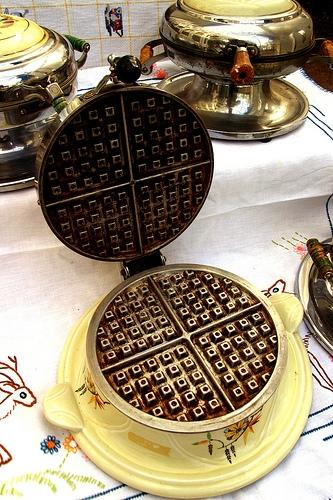}};
    \node[imgnode] at (4*\xstep, 0)
        {\includegraphics[width=\imgw cm, height=\imgw cm]{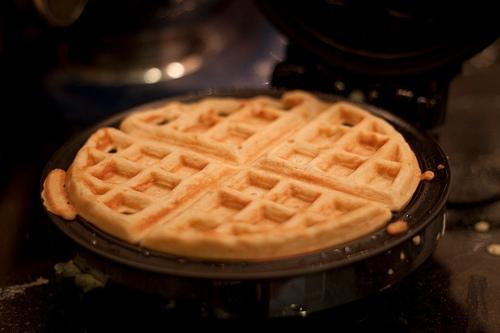}};
    \node[imgnode] at (5*\xstep, 0)
        {\includegraphics[width=\imgw cm, height=\imgw cm]{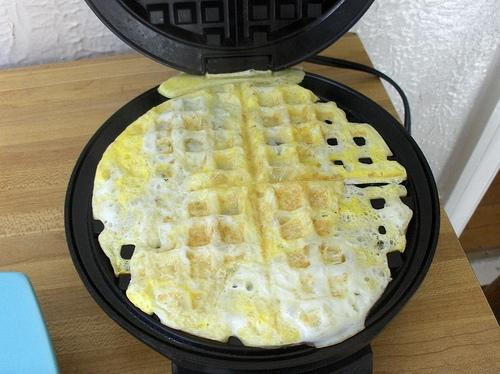}};

    \foreach \i in {1,2,3,4,5} {
        \draw[green, thick] (\i*\xstep - \imgw/2, \imgw/2) rectangle (\i*\xstep + \imgw/2, -\imgw/2);
    }

    \node[rlbl] at (-1.0, -\ystep) {CLIP};
    \node[imgnode] at (0, -\ystep)
        {\includegraphics[width=\imgw cm, height=\imgw cm]{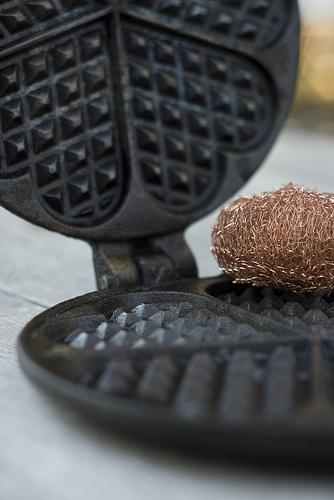}};
    \node[imgnode] at (1*\xstep, -\ystep)
        {\includegraphics[width=\imgw cm, height=\imgw cm]{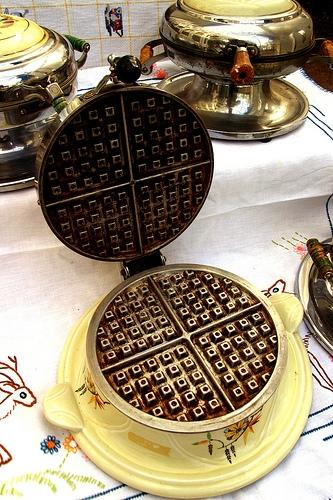}};
    \node[imgnode] at (2*\xstep, -\ystep)
        {\includegraphics[width=\imgw cm, height=\imgw cm]{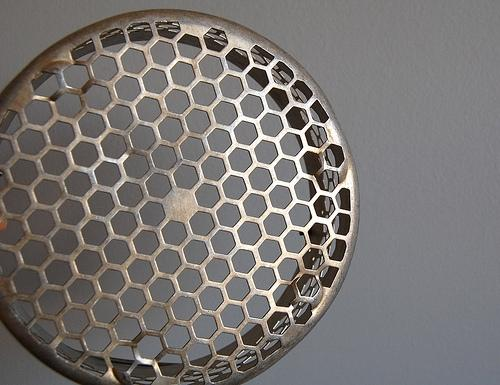}};
    \node[imgnode] at (3*\xstep, -\ystep)
        {\includegraphics[width=\imgw cm, height=\imgw cm]{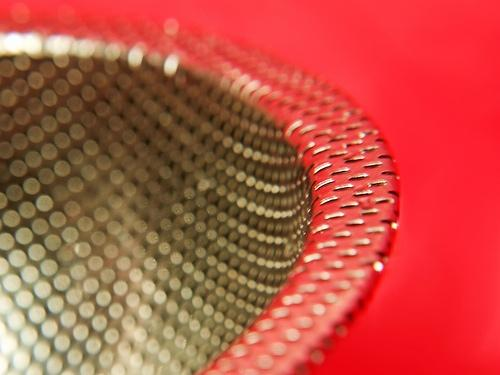}};
    \node[imgnode] at (4*\xstep, -\ystep)
        {\includegraphics[width=\imgw cm, height=\imgw cm]{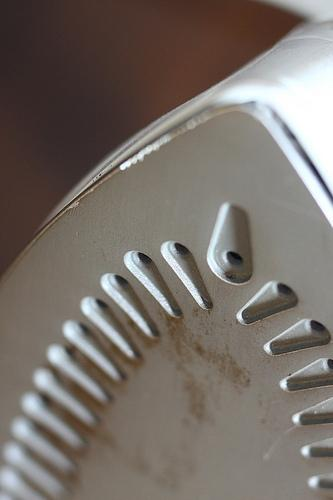}};
    \node[imgnode] at (5*\xstep, -\ystep)
        {\includegraphics[width=\imgw cm, height=\imgw cm]{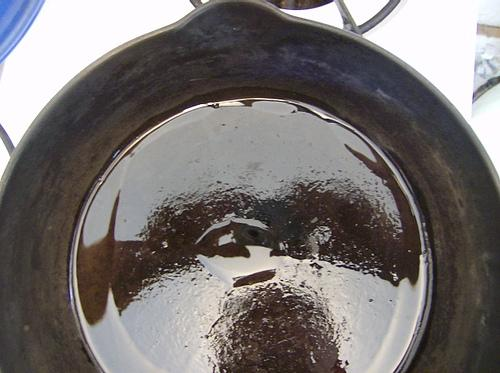}};

    \foreach \i in {1} {
        \draw[green, thick] (\i*\xstep - \imgw/2, -\ystep + \imgw/2) rectangle (\i*\xstep + \imgw/2, -\ystep - \imgw/2);
    }
    \foreach \i in {2,3,4,5} {
        \draw[red, thick] (\i*\xstep - \imgw/2, -\ystep + \imgw/2) rectangle (\i*\xstep + \imgw/2, -\ystep - \imgw/2);
    }

    \draw[gray, dashed, thin]
        (0.5*\xstep, \imgw/2+0.1) -- (0.5*\xstep, -\ystep - \imgw/2 - 0.1);
\end{tikzpicture}
\caption{Class: Waffle iron}
\label{fig:cross-modal-035713}
\end{subfigure}

\vspace{0.1em}

\begin{subfigure}{\textwidth}
\centering
\begin{tikzpicture}[
    imgnode/.style={inner sep=0pt, outer sep=0pt},
    rlbl/.style={font=\scriptsize\bfseries, rotate=90, anchor=south, xshift=-2pt},
    clbl/.style={font=\tiny, text=gray},
]
    \pgfmathsetmacro{\imgw}{1.6}
    \pgfmathsetmacro{\xstep}{1.75}
    \pgfmathsetmacro{\ystep}{1.72}

    \node[clbl] at (0, \imgw/2+0.2) {Query};
    \foreach \r in {1,...,5} {
        \node[clbl] at (\r*\xstep, \imgw/2+0.2) {Rank \r};
    }

    \node[rlbl] at (-1.0, 0) {DINOv3};
    \node[imgnode] at (0, 0)
        {\includegraphics[width=\imgw cm, height=\imgw cm]{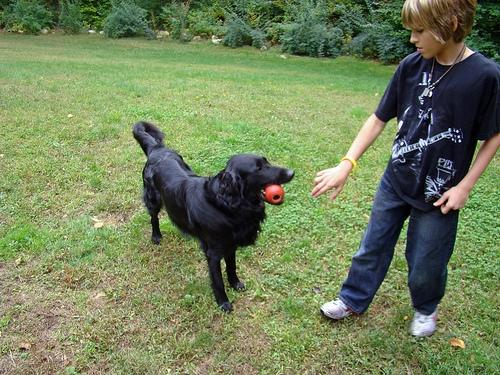}};
    \node[imgnode] at (1*\xstep, 0)
        {\includegraphics[width=\imgw cm, height=\imgw cm]{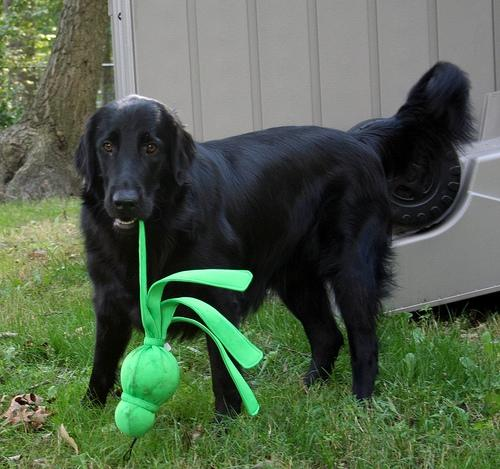}};
    \node[imgnode] at (2*\xstep, 0)
        {\includegraphics[width=\imgw cm, height=\imgw cm]{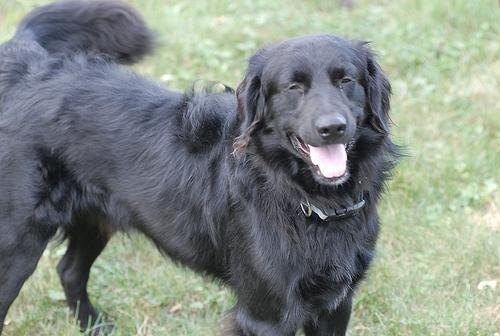}};
    \node[imgnode] at (3*\xstep, 0)
        {\includegraphics[width=\imgw cm, height=\imgw cm]{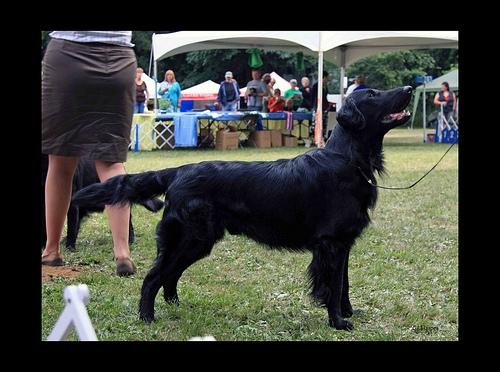}};
    \node[imgnode] at (4*\xstep, 0)
        {\includegraphics[width=\imgw cm, height=\imgw cm]{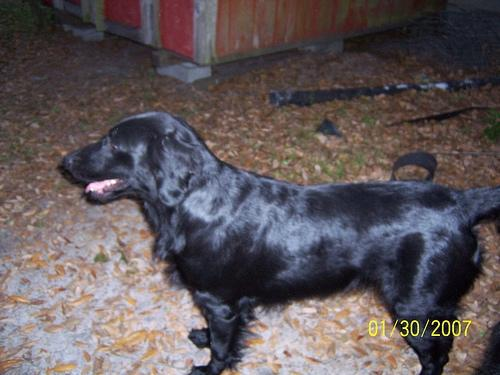}};
    \node[imgnode] at (5*\xstep, 0)
        {\includegraphics[width=\imgw cm, height=\imgw cm]{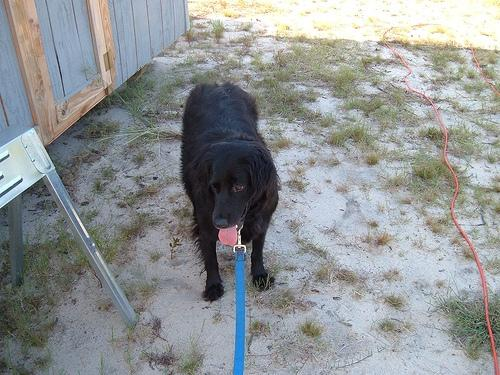}};

    \foreach \i in {1,3,4,5} {
        \draw[green, thick] (\i*\xstep - \imgw/2, \imgw/2) rectangle (\i*\xstep + \imgw/2, -\imgw/2);
    }
    \draw[red, thick] (2*\xstep - \imgw/2, \imgw/2) rectangle (2*\xstep + \imgw/2, -\imgw/2);

    \node[rlbl] at (-1.0, -\ystep) {CLIP};
    \node[imgnode] at (0, -\ystep)
        {\includegraphics[width=\imgw cm, height=\imgw cm]{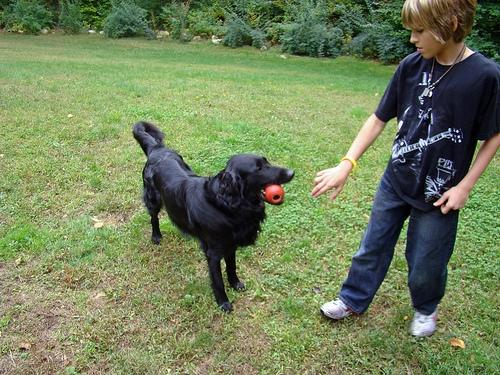}};
    \node[imgnode] at (1*\xstep, -\ystep)
        {\includegraphics[width=\imgw cm, height=\imgw cm]{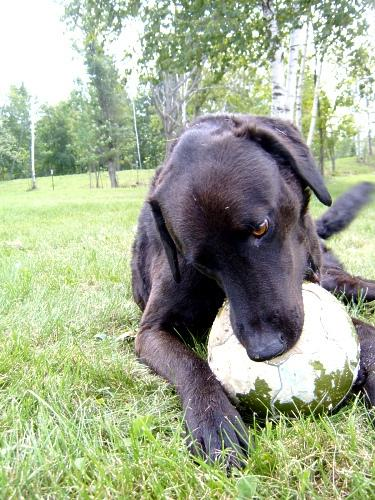}};
    \node[imgnode] at (2*\xstep, -\ystep)
        {\includegraphics[width=\imgw cm, height=\imgw cm]{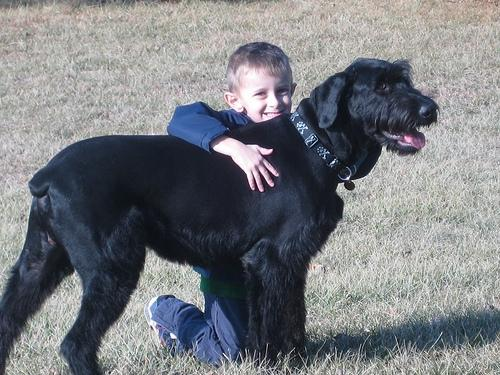}};
    \node[imgnode] at (3*\xstep, -\ystep)
        {\includegraphics[width=\imgw cm, height=\imgw cm]{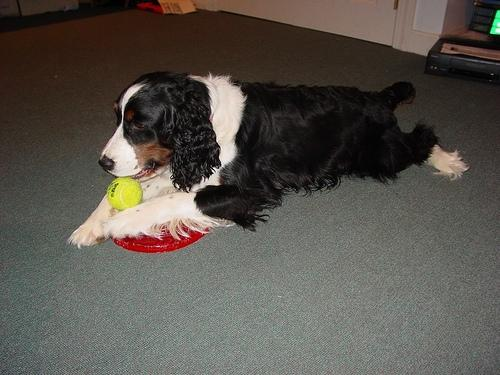}};
    \node[imgnode] at (4*\xstep, -\ystep)
        {\includegraphics[width=\imgw cm, height=\imgw cm]{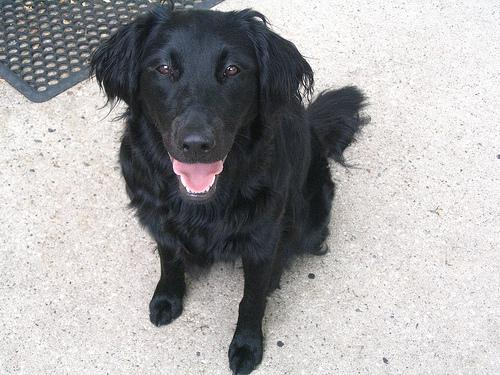}};
    \node[imgnode] at (5*\xstep, -\ystep)
        {\includegraphics[width=\imgw cm, height=\imgw cm]{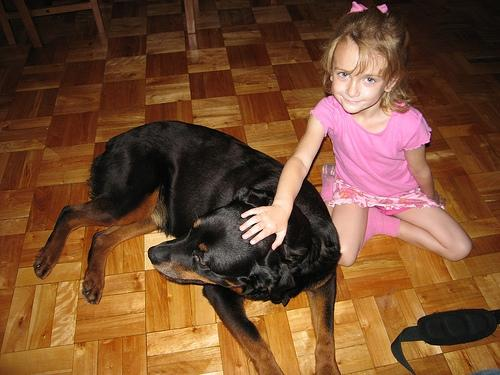}};

    \foreach \i in {4} {
        \draw[green, thick] (\i*\xstep - \imgw/2, -\ystep + \imgw/2) rectangle (\i*\xstep + \imgw/2, -\ystep - \imgw/2);
    }
    \foreach \i in {1,2,3,5} {
        \draw[red, thick] (\i*\xstep - \imgw/2, -\ystep + \imgw/2) rectangle (\i*\xstep + \imgw/2, -\ystep - \imgw/2);
    }

    \draw[gray, dashed, thin]
        (0.5*\xstep, \imgw/2+0.1) -- (0.5*\xstep, -\ystep - \imgw/2 - 0.1);
\end{tikzpicture}
\caption{Class: Flat-coated retriever}
\label{fig:cross-modal-045962}
\end{subfigure}

\vspace{0.1em}

\begin{subfigure}{\textwidth}
\centering
\begin{tikzpicture}[
    imgnode/.style={inner sep=0pt, outer sep=0pt},
    rlbl/.style={font=\scriptsize\bfseries, rotate=90, anchor=south, xshift=-2pt},
    clbl/.style={font=\tiny, text=gray},
]
    \pgfmathsetmacro{\imgw}{1.6}
    \pgfmathsetmacro{\xstep}{1.75}
    \pgfmathsetmacro{\ystep}{1.72}

    \node[clbl] at (0, \imgw/2+0.2) {Query};
    \foreach \r in {1,...,5} {
        \node[clbl] at (\r*\xstep, \imgw/2+0.2) {Rank \r};
    }

    \node[rlbl] at (-1.0, 0) {DINOv3};
    \node[imgnode] at (0, 0)
        {\includegraphics[width=\imgw cm, height=\imgw cm]{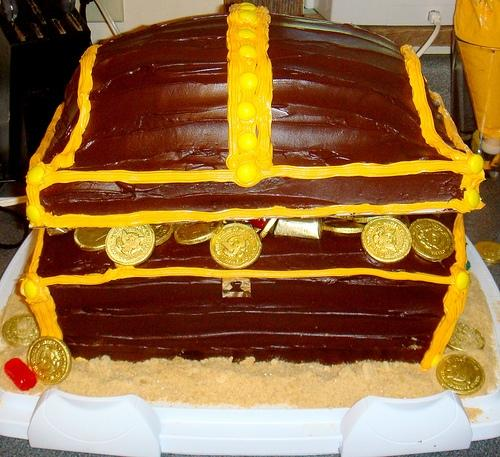}};
    \node[imgnode] at (1*\xstep, 0)
        {\includegraphics[width=\imgw cm, height=\imgw cm]{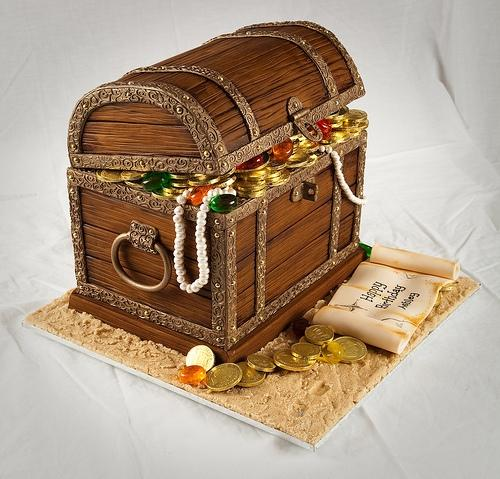}};
    \node[imgnode] at (2*\xstep, 0)
        {\includegraphics[width=\imgw cm, height=\imgw cm]{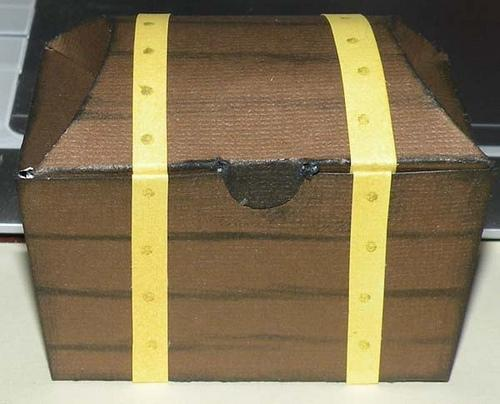}};
    \node[imgnode] at (3*\xstep, 0)
        {\includegraphics[width=\imgw cm, height=\imgw cm]{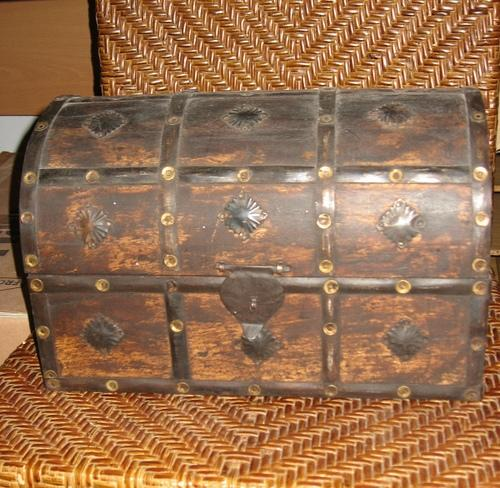}};
    \node[imgnode] at (4*\xstep, 0)
        {\includegraphics[width=\imgw cm, height=\imgw cm]{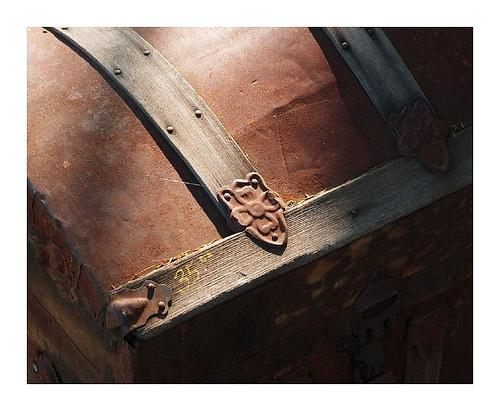}};
    \node[imgnode] at (5*\xstep, 0)
        {\includegraphics[width=\imgw cm, height=\imgw cm]{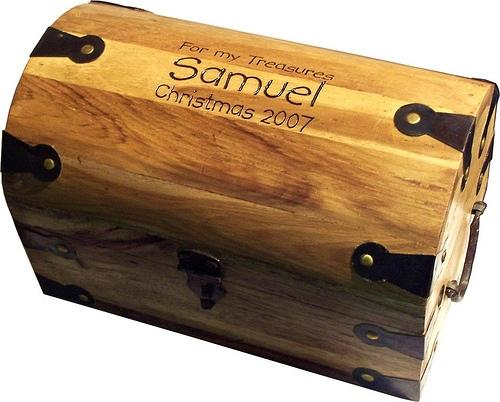}};

    \foreach \i in {1,2,3,4,5} {
        \draw[green, thick] (\i*\xstep - \imgw/2, \imgw/2) rectangle (\i*\xstep + \imgw/2, -\imgw/2);
    }

    \node[rlbl] at (-1.0, -\ystep) {CLIP};
    \node[imgnode] at (0, -\ystep)
        {\includegraphics[width=\imgw cm, height=\imgw cm]{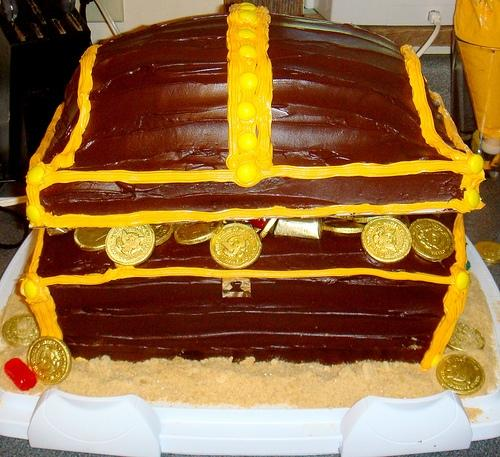}};
    \node[imgnode] at (1*\xstep, -\ystep)
        {\includegraphics[width=\imgw cm, height=\imgw cm]{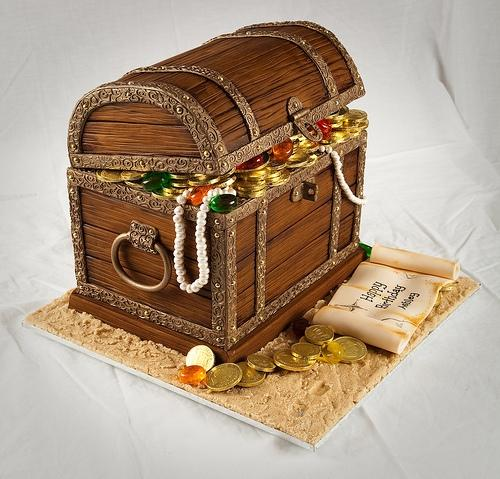}};
    \node[imgnode] at (2*\xstep, -\ystep)
        {\includegraphics[width=\imgw cm, height=\imgw cm]{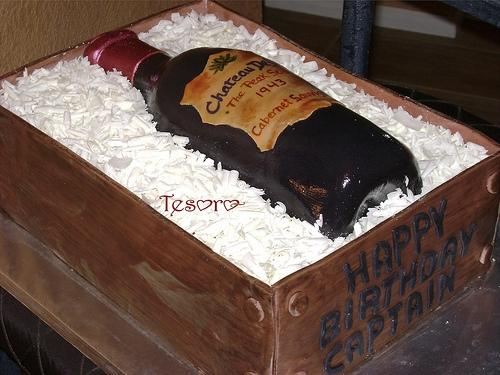}};
    \node[imgnode] at (3*\xstep, -\ystep)
        {\includegraphics[width=\imgw cm, height=\imgw cm]{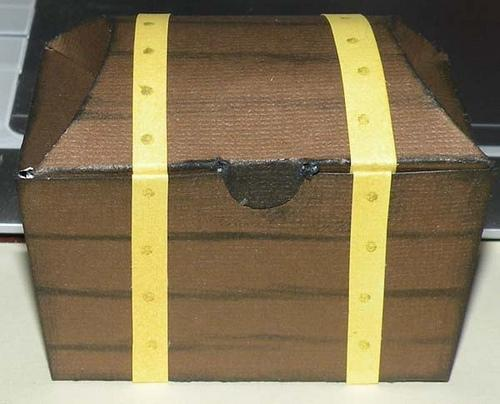}};
    \node[imgnode] at (4*\xstep, -\ystep)
        {\includegraphics[width=\imgw cm, height=\imgw cm]{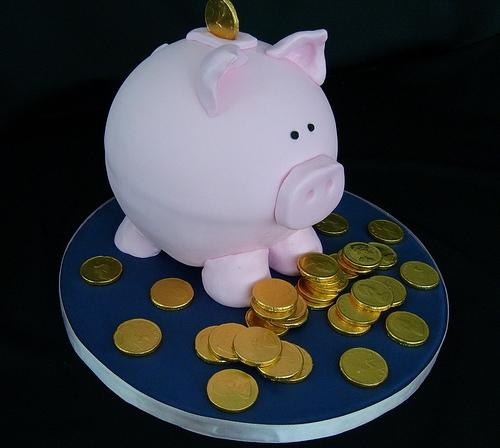}};
    \node[imgnode] at (5*\xstep, -\ystep)
        {\includegraphics[width=\imgw cm, height=\imgw cm]{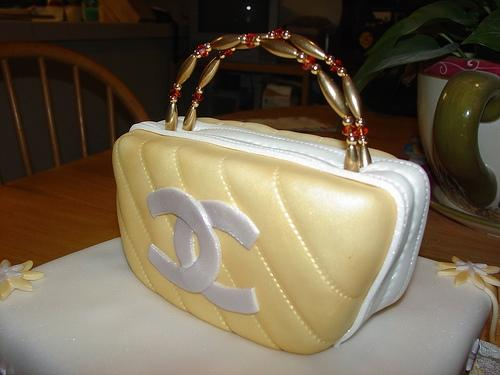}};

    \foreach \i in {1,3} {
        \draw[green, thick] (\i*\xstep - \imgw/2, -\ystep + \imgw/2) rectangle (\i*\xstep + \imgw/2, -\ystep - \imgw/2);
    }
    \foreach \i in {2,4,5} {
        \draw[red, thick] (\i*\xstep - \imgw/2, -\ystep + \imgw/2) rectangle (\i*\xstep + \imgw/2, -\ystep - \imgw/2);
    }

    \draw[gray, dashed, thin]
        (0.5*\xstep, \imgw/2+0.1) -- (0.5*\xstep, -\ystep - \imgw/2 - 0.1);
\end{tikzpicture}
\caption{Class: Chest}
\label{fig:cross-modal-048598}
\end{subfigure}

\caption{Intra-modal retrieval comparison between DINOv3 (top of each panel) and CLIP (bottom of each panel). Here, we take four diverse classes to showcase DINOv3's superior image retrieval (visual discrimination) capabilities. Each row shows the query image (left) and the top-5 retrieved images. Green frames indicate correct class retrievals; red frames indicate incorrect ones.}
\label{fig:cross-modal-all}
\end{figure}

A key strength of pure vision encoders is their visual discriminability, i.e., they capture fine-grained details in a query image better than a model trained jointly on cross-modal data (e.g., CLIP). In \cref{app:retrieval}, we presented quantitative results on the cross-modal and intra-modal capabilities of CLIP and the DINOv3 encoder in \METHODNAME. While the former demonstrated better cross-modal retrieval abilities, this was expected, since CLIP was explicitly trained for this. However, we argue that the improvements of \METHODNAME stem from the \textit{visual} discrimination abilities of a purely vision-trained encoder, i.e., DINOv3 in this case. This is why we observed improved image-to-image (intra-modal) retrieval results for DINOv3 over CLIP. In this section, we present some qualitative results in \cref{fig:cross-modal-all}, demonstrating DINOv3's superior intra-modal capabilities.   

\section{Explainable decision rules}\label{sec:sankey}
The primary benefit of concept bottleneck models is that decisions can be explained by a linear combination of understandable concepts. We investigate the decisions made by \METHODNAME and CLIP-CBM by looking at the top $k$ contributing concepts leading to the final class prediction.
The contribution of a concept to a class is calculated as the mean concept activation for that class multiplied by the corresponding classifier weight for the concept.
This quantity represents the average contribution of a concept to the predicted logit of the class across all test images of that class.

\begin{figure}[tb]
    \centering
    \begin{subfigure}{0.49\linewidth}
        \centering
        \includegraphics[width=\linewidth]{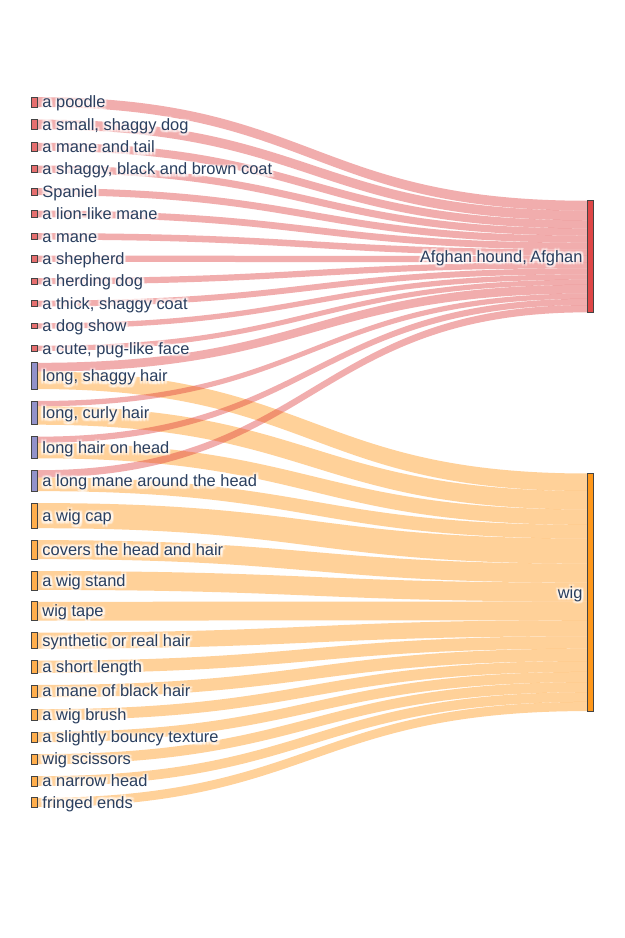}
        \caption{\METHODNAME}
        \label{fig:sankey_ours}
    \end{subfigure}
    \hfill
    \begin{subfigure}{0.49\linewidth}
        \centering
        \includegraphics[width=\linewidth]{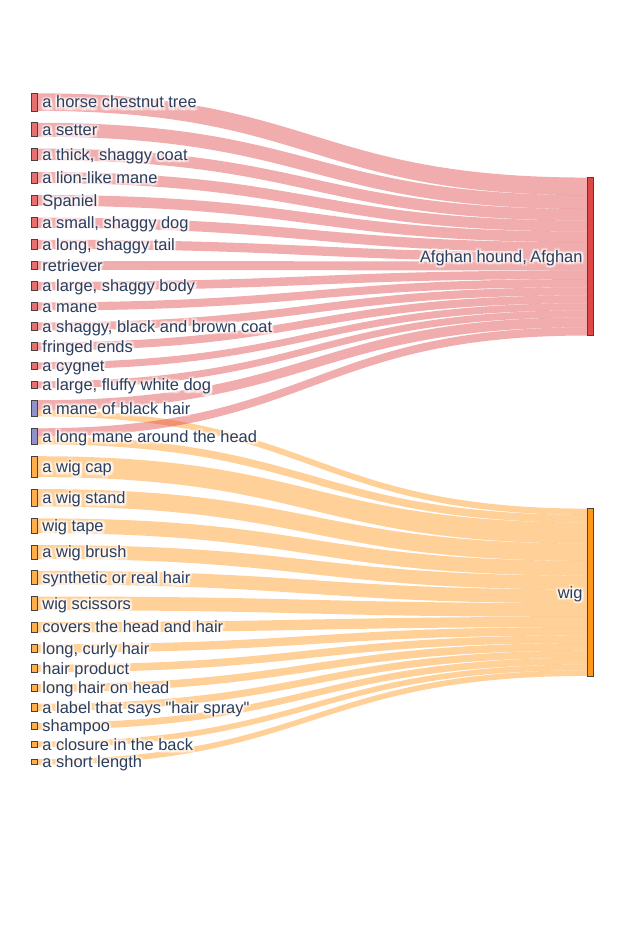}
        \caption{CLIP-CBM}
        \label{fig:sankey_clip}
    \end{subfigure}
    \vspace{10pt}
    \caption{Visualization of \METHODNAME (with DINOv3 ViT-B/16) and CLIP-CBM (with CLIP ViT-B/16) decision contributions for two ImageNet classes. Each concept node (left) is connected to a class node (right) by a link whose width is proportional to the mean concept activation for that class multiplied by the corresponding classifier weight.
    The shared concepts reveal visual evidence that the model relies on for both predictions simultaneously.
    \texttt{Afghan hound} and \texttt{wig} share hair-related concepts (Afghan hounds are characterized by very long coats), but Afghan hounds are distinguished by their relation to other dog concepts while \texttt{wig} is distinguished by hairdressing-related concepts.
    }
    \label{fig:sankey-afghan}
\end{figure}

In \cref{fig:sankey-afghan}, we show the top $k=16$ concepts for the ImageNet classes \texttt{Afghan hound} and \texttt{wig}.
Interestingly, \METHODNAME relies on more shared concepts (\texttt{long, shaggy hair}, \texttt{long, curly hair}, \texttt{long hair on head}, and \texttt{long mane around the head}) than CLIP-CBM (\texttt{a mane of black hair} and \texttt{a long mane around the head}).
Both methods distinguish between \texttt{Afghan hound} and \texttt{wig} by their relation to other dog concepts or to other hairdressing concepts, respectively.
However, CLIP-CBM scores high on some unexpected concepts such as \texttt{a horse chestnut tree} and \texttt{a cygnet} for \texttt{Afghan hound}. 

\begin{figure}[tb]
    \centering
    \begin{subfigure}{0.49\linewidth}
        \centering
        \includegraphics[width=\linewidth]{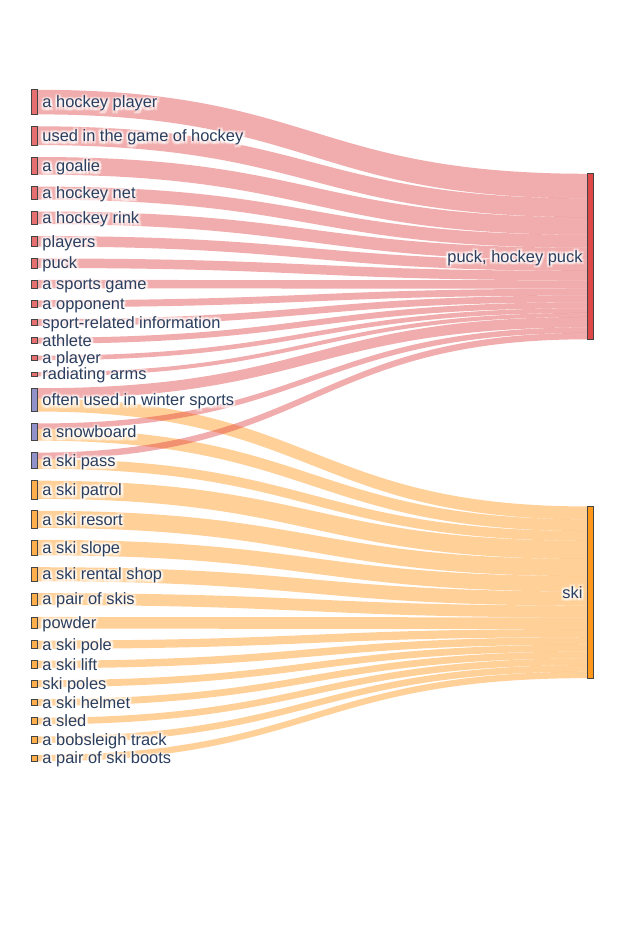}
        \caption{\METHODNAME}
        \label{fig:sankey_ours_ski}
    \end{subfigure}
    \hfill
    \begin{subfigure}{0.49\linewidth}
        \centering
        \includegraphics[width=\linewidth]{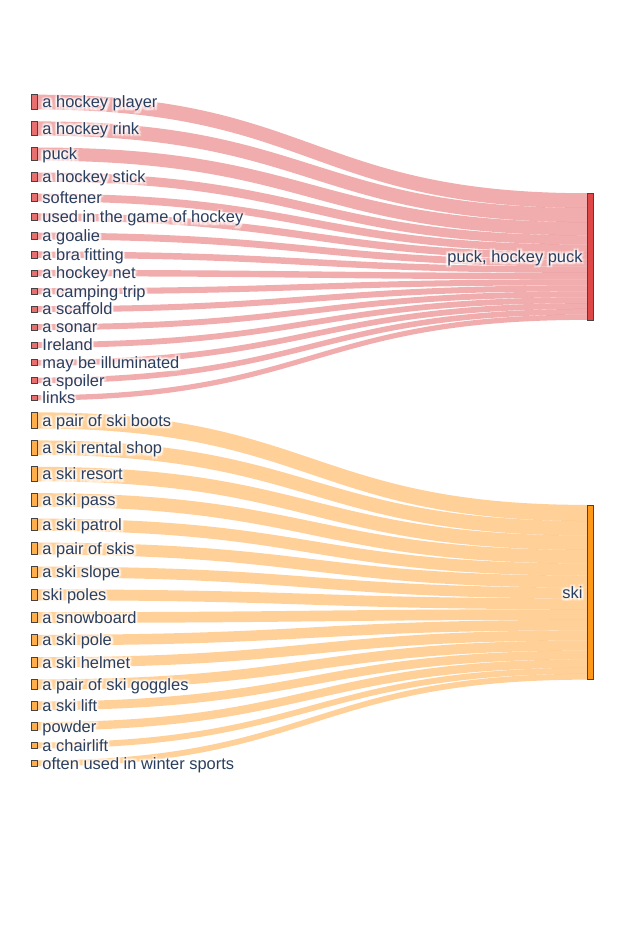}
        \caption{CLIP-CBM}
        \label{fig:sankey_clip_ski}
    \end{subfigure}
    \vspace{10pt}
    \caption{Visualization of \METHODNAME (with DINOv3 ViT-B/16) and CLIP-CBM (with CLIP ViT-B/16) decision contributions for two ImageNet classes: \texttt{puck} and \texttt{ski}. Each concept node (left) is connected to a class node (right) by a link whose width is proportional to the mean concept activation for that class multiplied by the corresponding classifier weight.
    Here we notice a stronger visual discrimination performance from \METHODNAME, as opposed to the CLIP-based CBM, which, in its top concept activations, confuses \texttt{puck} with \texttt{Ireland}, which is a country, or more semantic concepts such as \texttt{may be illuminated}.
    }
    \label{fig:sankey-ski}
\end{figure}

In \cref{fig:sankey-ski}, we demonstrate a recurring theme in our paper, i.e., CLIP's reliance on broad semantic concepts, which may often be irrelevant. For example, to predict the class \texttt{puck}, it uses \texttt{Ireland} and \texttt{may be illuminated} as explanations, which are not visually relevant to the class. 

\begin{figure}[tb]
    \centering
    \begin{subfigure}{0.49\linewidth}
        \centering
        \includegraphics[width=\linewidth]{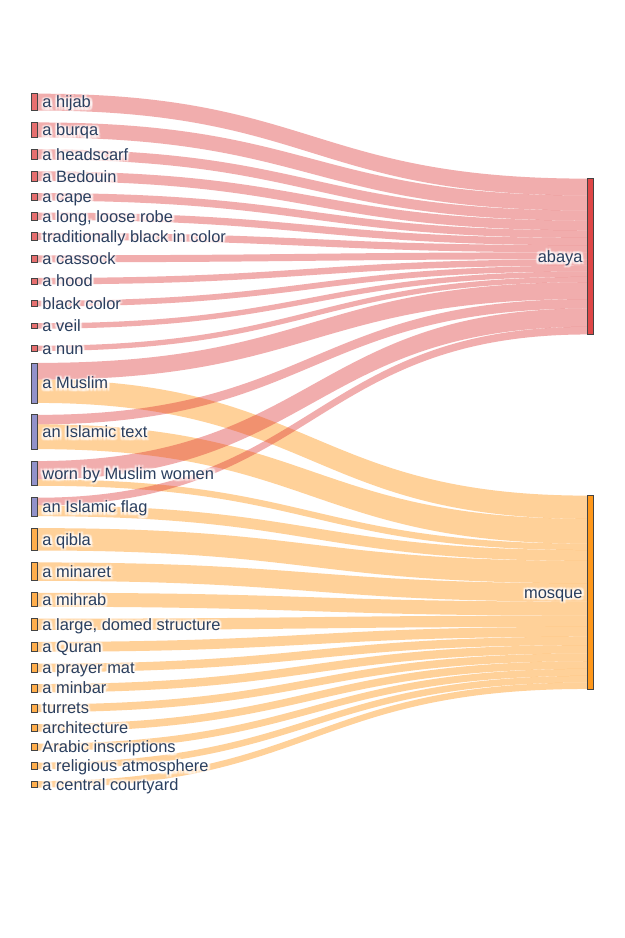}
        \caption{\METHODNAME}
        \label{fig:sankey_ours_mosque}
    \end{subfigure}
    \hfill
    \begin{subfigure}{0.49\linewidth}
        \centering
        \includegraphics[width=\linewidth]{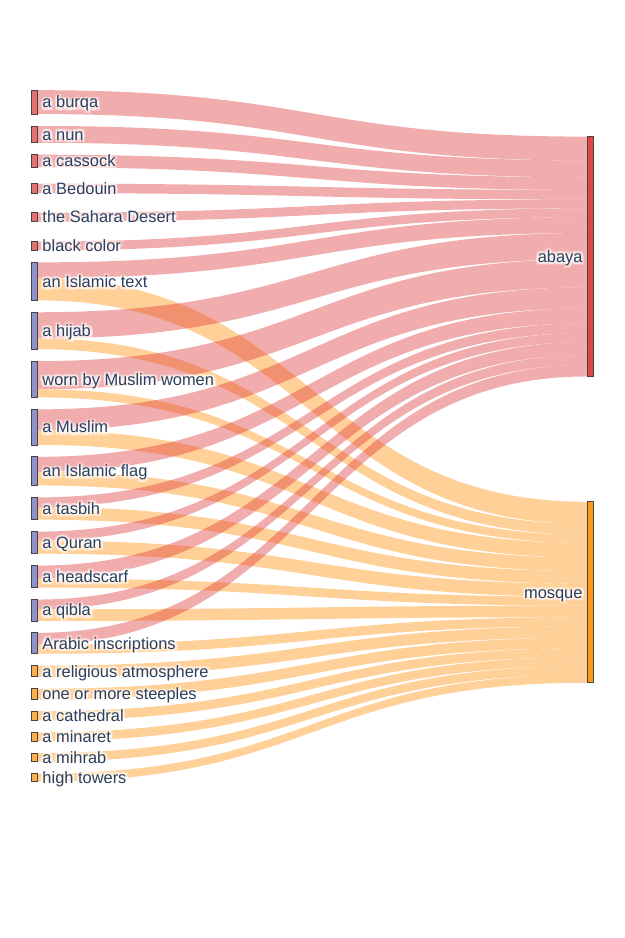}
        \caption{CLIP-CBM}
        \label{fig:sankey_clip_mosque}
    \end{subfigure}
    \vspace{10pt}
    \caption{Visualization of \METHODNAME (with DINOv3 ViT-B/16) and CLIP-CBM (with CLIP ViT-B/16) decision contributions for two ImageNet classes: \texttt{abaya} and \texttt{mosque}. Each concept node (left) is connected to a class node (right) by a link whose width is proportional to the mean concept activation for that class multiplied by the corresponding classifier weight. The CLIP-based CBM mixes up overlapping concepts across semantically related classes (\texttt{abaya}, which is a garment, and \texttt{mosque}, which is a place of religious worship) to a greater degree than \METHODNAME.}

    \label{fig:sankey-mosque}
\end{figure}

In \cref{fig:sankey-mosque}, we notice that the CLIP-based CBM mixes up overlapping concepts across semantically related classes (\texttt{abaya}, which is a garment, and \texttt{mosque}, which is a place of religious worship, both relating to the same religion) to a greater degree than \METHODNAME, suggesting the improvement that visual discrimination brings to this task. 

\begin{figure}
    \centering
    \begin{subfigure}{0.49\linewidth}
        \centering
        \includegraphics[width=0.5\linewidth]{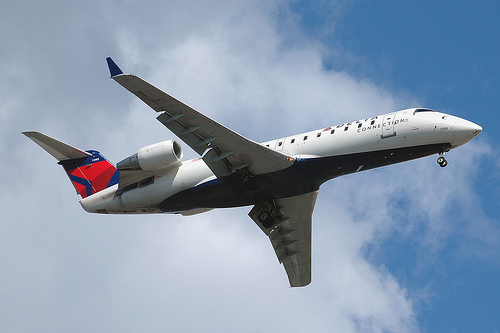}
    \end{subfigure}
    \hfill
    \begin{subfigure}{0.49\linewidth}
        \centering
        \includegraphics[width=0.3\linewidth]{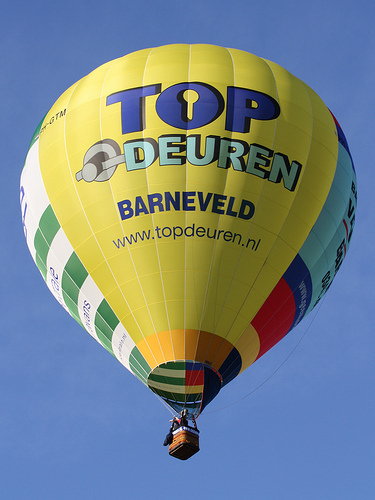}
    \end{subfigure}
    \\
    \vspace{-10pt}
    \begin{subfigure}{0.49\linewidth}
        \centering
        \includegraphics[width=\linewidth]{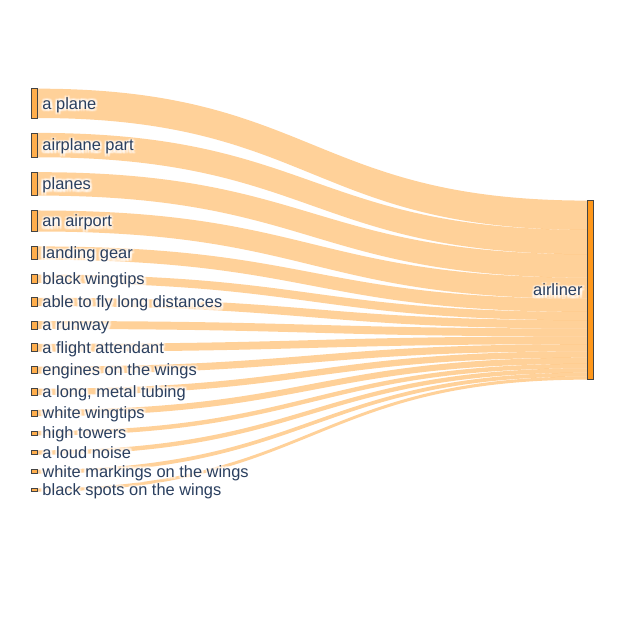}
    \end{subfigure}
    \hfill
    \begin{subfigure}{0.49\linewidth}
        \centering
        \includegraphics[width=\linewidth]{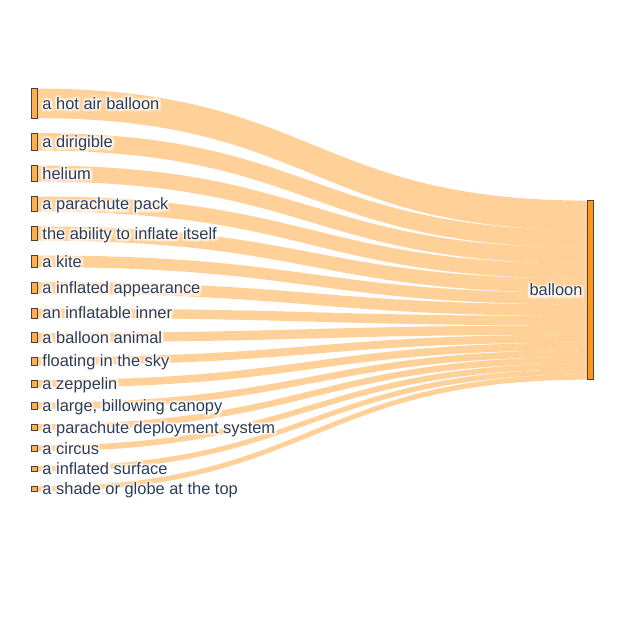}
    \end{subfigure}
    \\
    \vspace{-20pt}
    \begin{subfigure}{0.49\linewidth}
        \centering
        \includegraphics[width=0.4\linewidth]{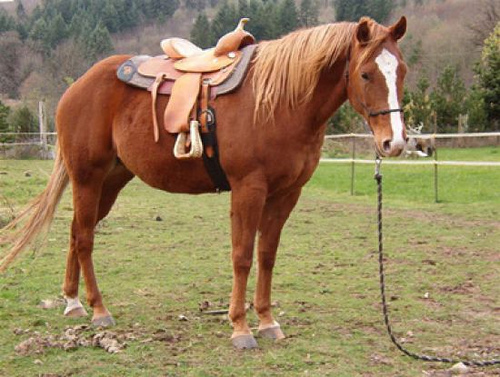}
    \end{subfigure}
    \hfill
    \begin{subfigure}{0.49\linewidth}
        \centering
        \includegraphics[width=0.5\linewidth]{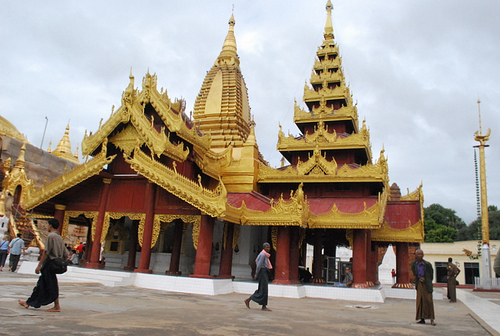}
    \end{subfigure}
    \vspace{-10pt}
    \begin{subfigure}{0.49\linewidth}
        \centering
        \includegraphics[width=\linewidth]{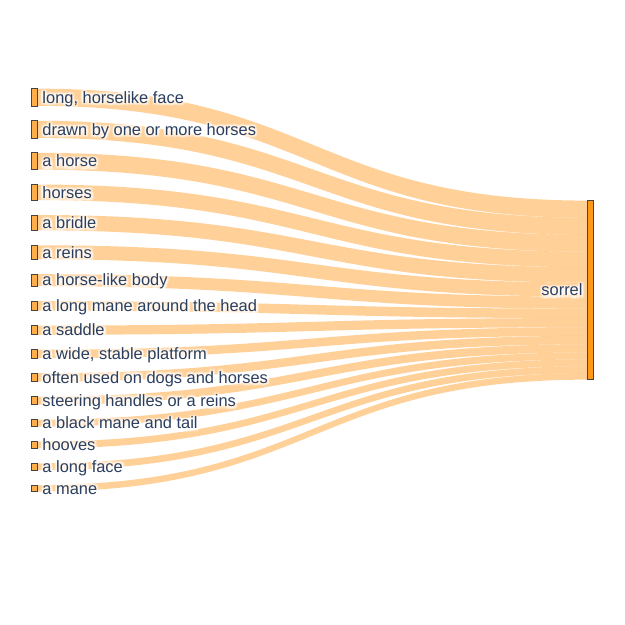}
    \end{subfigure}
    \hfill
    \begin{subfigure}{0.49\linewidth}
        \centering
        \includegraphics[width=\linewidth]{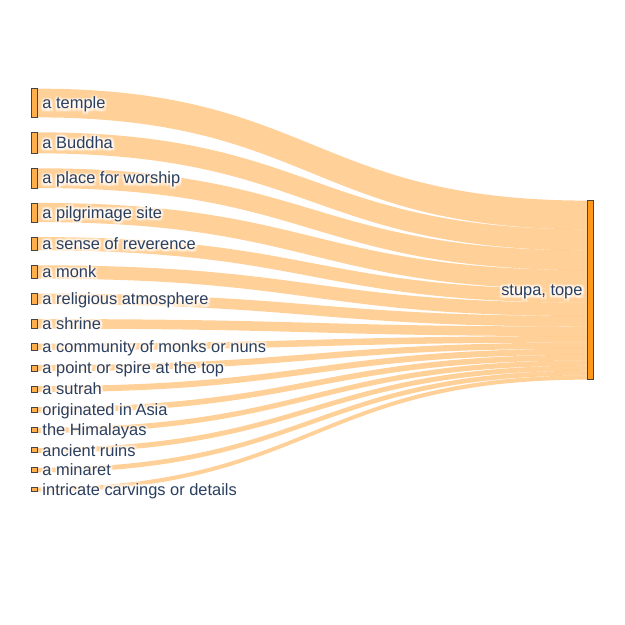}
    \end{subfigure}
    \caption{Visualization of \METHODNAME (with DINOv3 ViT-B/16) decision contributions for four different ImageNet classes. An example image of each class is displayed above its diagram.}
    \label{fig:individual}
\end{figure}

Finally, in \cref{fig:individual}, we present individual concept activations of \METHODNAME for four different ImageNet-1k classes---we observe concepts that are both visually relevant and accurate across these diverse classes.

\section{Impact Statement}\label{sec:impact}

Our work is about the interpretability of vision and vision-language models for the classification task through concept bottleneck models.
The potential positive impact of our work is increased transparency in model classification decisions, which enables practitioners to audit what features a model uses for classification decisions by mapping these features through a set of human-interpretable concepts.
Increased transparency is valuable in high-stakes domains such as ecological monitoring or medical imaging, where there is an increased importance placed on trust and accountability.

We acknowledge the potential for negative impact as well and identify two potential concerns.
The first is that concept-based explanations may create an illusion of interpretability if the concept set used is incomplete or biased.
Systematic failure modes may still remain hidden in the calculation of concept responses, as the vision and text backbones are still black boxes.
The second is that the learned bridge between vision and language representation spaces will inherit any biases already present in the frozen backbones (CLIP, DINOv2, DINOv3).
We encourage users to critically examine the concept set used in the deployment of this method and to thoroughly evaluate model behavior across sensitive distribution shifts.

\end{document}